\documentclass[10pt,a4paper]{article}

\usepackage[utf8]{inputenc}
\usepackage[T1]{fontenc}
\usepackage{lmodern}
\usepackage[margin=2.3cm]{geometry}
\usepackage{microtype}
\usepackage{booktabs}
\usepackage{array}
\usepackage{graphicx}
\usepackage{enumitem}
\usepackage{xcolor}
\usepackage{amsmath,amssymb}
\usepackage{tikz}
\usetikzlibrary{positioning,arrows.meta,fit,backgrounds,calc,decorations.pathreplacing,shapes.geometric}
\usepackage{pgfplots}
\pgfplotsset{compat=1.17}
\usepackage[numbers,sort&compress]{natbib}
\usepackage{caption}
\usepackage[colorlinks=true,linkcolor=blue!50!black,citecolor=blue!50!black,urlcolor=blue!50!black]{hyperref}
\usepackage[capitalise,nameinlink]{cleveref}

\setlist{nosep,leftmargin=1.4em}
\newcommand{\NeighbourTolerance}{0.1}
\newcommand{\SixSmallCommit}{a68b07c27}

\newcommand{\SixSmallLayers}{4, 5, 6, 7}
\newcommand{\SixSmallAssocs}{6}
\newcommand{\SixSmallEfficacy}{100\%}
\newcommand{\SixSmallParaphrase}{71\%}
\newcommand{\SixSmallKept}{67/83/33\%}
\newcommand{\SixSmallShift}{0.09 (0.06--0.12)}
\newcommand{\SixSmallMaxShift}{0.18 (0.15--0.23)}

\newcommand{\SixSmallEfficacyBf}{100\%}
\newcommand{\SixSmallParaphraseBf}{71\%}
\newcommand{\SixSmallMoments}{5.2\,s (5.1--5.2\,s)}

\newcommand{\SixSmallSearch}{5.9\,s (5.8--5.9\,s)}
\newcommand{\SixSmallSolve}{163\,s (156--168\,s)}
\newcommand{\SixSmallPasses}{93}
\newcommand{\SixSmallKeys}{2{,}621 (2{,}572--2{,}654)}
\newcommand{\SixSmallLambda}{209 (204--217)}
\newcommand{\SixSmallRelNorm}{0.125 (0.122--0.127)}

\newcommand{\SixSmallResidual}{0.10 (0.10--0.11)}
\newcommand{\SixSmallDrift}{0.17 (0.17--0.18)}
\newcommand{\SixSmallShare}{0.90}
\newcommand{\SixSmallGapMax}{0.02}

\newcommand{\SixSmallStepsMax}{17}

\newcommand{\SixLargeLayers}{5, 6, 7, 8, 9}

\newcommand{\SixLargeEfficacy}{100\%}
\newcommand{\SixLargeParaphrase}{57\%}
\newcommand{\SixLargeKept}{100\%}
\newcommand{\SixLargeShift}{0.02 (0.02--0.03)}
\newcommand{\SixLargeMaxShift}{0.05 (0.03--0.08)}

\newcommand{\SixLargeParaphraseBf}{57\%}
\newcommand{\SixLargeMoments}{50\,s (48--51\,s)}

\newcommand{\SixLargeSearch}{30\,s}
\newcommand{\SixLargeSolve}{1709\,s (1653--1773\,s)}
\newcommand{\SixLargePasses}{131}

\newcommand{\SixLargeResidual}{0.10 (0.10--0.11)}
\newcommand{\SixLargeDrift}{0.11}
\newcommand{\SixLargeShare}{0.90}
\newcommand{\SixLargeGapMax}{0.00}

\newcommand{\ScaleTenEfficacy}{90\%}
\newcommand{\ScaleTenParaphrase}{50/50/40\%}
\newcommand{\ScaleTenKept}{50/100/38\%}

\newcommand{\ScaleTenFailed}{\code{f6}}

\newcommand{\ScaleTenSearch}{18\,s}
\newcommand{\ScaleTenSolve}{128\,s (125--131\,s)}

\newcommand{\ScaleHundredEfficacy}{5\%}

\newcommand{\ScaleHundredSearch}{118\,s (118--119\,s)}
\newcommand{\ScaleHundredSolve}{741\,s (726--757\,s)}

\newcommand{\ScaleHundredKeys}{29{,}359 (28{,}695--30{,}028)}

\newcommand{\ScaleHundredResidual}{0.90 (0.89--0.90)}

\newcommand{\ScaleHundredShare}{0.12 (0.11--0.14)}
\newcommand{\ScaleHundredGapMax}{1.04}

\newcommand{\ScaleHundredConverged}{98}
\newcommand{\ScaleHundredSubjectsMean}{20 (20--21)}

\newcommand{\ScaleHundredUnkeptEfficacy}{100\%}
\newcommand{\ScaleHundredUnkeptParaphrase}{44\%}
\newcommand{\ScaleHundredUnkeptKept}{0\%}

\newcommand{\ScaleHundredUnkeptSearch}{119\,s (118--119\,s)}
\newcommand{\ScaleHundredUnkeptSolve}{178\,s (177--179\,s)}

\newcommand{\ScaleHundredUnkeptKeys}{2{,}523}

\newcommand{\ScaleHundredUnkeptResidual}{0.53}

\newcommand{\ScaleHundredUnkeptShare}{0.90}

\newcommand{\ArchLlamaSmallEfficacy}{100\%}
\newcommand{\ArchLlamaSmallParaphrase}{86\%}
\newcommand{\ArchLlamaSmallKept}{100/100/83\%}

\newcommand{\ArchQwenTwoEfficacy}{100\%}
\newcommand{\ArchQwenTwoParaphrase}{14\%}
\newcommand{\ArchQwenTwoKept}{83/67/67\%}
\newcommand{\ArchQwenTwoShift}{0.09 (0.07--0.11)}

\newcommand{\ArchQwenFiveSmallEfficacy}{100\%}
\newcommand{\ArchQwenFiveSmallParaphrase}{86\%}
\newcommand{\ArchQwenFiveSmallKept}{67/83/83\%}

\newcommand{\ArchLlamaEightEfficacy}{100\%}
\newcommand{\ArchLlamaEightParaphrase}{86\%}
\newcommand{\ArchLlamaEightKept}{100\%}

\newcommand{\ArchLlamaEightMaxShift}{0.05 (0.03--0.06)}

\newcommand{\ArchLlamaEightEfficacyBf}{100\%}

\newcommand{\ArchLlamaEightSearch}{15\,s}
\newcommand{\ArchLlamaEightSolve}{1721\,s (1684--1791\,s)}

\newcommand{\ArchLlamaEightFpEfficacy}{100\%}
\newcommand{\ArchLlamaEightFpParaphrase}{86\%}
\newcommand{\ArchLlamaEightFpKept}{100\%}

\newcommand{\ArchLlamaEightFpMaxShift}{0.07 (0.05--0.08)}

\newcommand{\ArchLlamaEightFpSearch}{21\,s}
\newcommand{\ArchLlamaEightFpSolve}{1618\,s (1525--1774\,s)}

\newcommand{\RelKyotoUnkeptIdentical}{identical}
\newcommand{\RelKyotoUnkeptShift}{1.06}
\newcommand{\RelKyotoUnkeptKept}{22\%}

\newcommand{\RelKyotoUnkeptUnnamedMax}{2.27}

\newcommand{\RelKyotoUnkeptSolve}{0.3\,s (0.3--0.4\,s)}
\newcommand{\RelKyotoUnkeptKeys}{9}

\newcommand{\RelKyotoKeptShift}{0.18 (0.11--0.22)}
\newcommand{\RelKyotoKeptKept}{78/44/44\%}
\newcommand{\RelKyotoKeptSubjects}{32}
\newcommand{\RelKyotoKeptNamedCount}{3/2/3}
\newcommand{\RelKyotoKeptNamedEvery}{South Korea, China}

\newcommand{\RelKyotoKeptUnnamedMax}{0.56/1.09/0.61}
\newcommand{\RelKyotoKeptNamedMax}{0.02/0.01/0.02}
\newcommand{\RelKyotoKeptSolve}{3.2\,s (2.9--3.4\,s)}
\newcommand{\RelKyotoKeptKeys}{279 (271--287)}

\newcommand{\RelEraseUnkeptShift}{3.16}
\newcommand{\RelEraseUnkeptKept}{0\%}

\newcommand{\RelEraseUnkeptUnnamedMax}{6.46}

\newcommand{\RelEraseKeptShift}{0.23 (0.18--0.29)}
\newcommand{\RelEraseKeptKept}{56/44/33\%}

\newcommand{\RelEraseKeptNamedCount}{5/3/3}

\newcommand{\RelEraseKeptUnnamedMax}{0.64/0.88/0.68}
\newcommand{\RelEraseKeptNamedMax}{0.03}

\newcommand{\DonorRuns}{3}
\newcommand{\DonorHoldsBase}{0}
\newcommand{\DonorHoldsDonor}{3/2/4}
\newcommand{\DonorEnergyFour}{37/38/36\%}
\newcommand{\DonorHoldsFour}{0}

\newcommand{\DonorEnergySixteen}{64/66/63\%}
\newcommand{\DonorHoldsSixteen}{1/1/2}

\newcommand{\DonorEnergySixtyFour}{88/89/88\%}
\newcommand{\DonorHoldsSixtyFour}{2/1/2}
\newcommand{\DonorSitesSixtyFour}{196}

\newcommand{\DonorMaxGap}{0.31 (0.29--0.32)}
\newcommand{\DonorSameSet}{in 0 of 3 runs}
\newcommand{\DonorFacts}{6}
\newcommand{\VariantCommit}{b154f20d9}
\newcommand{\VariantEfficacy}{0\%}
\newcommand{\VariantSteps}{80}
\newcommand{\VariantLoss}{4.1}

\newcommand{\VariantSolve}{16432\,s (15649--17726\,s)}
\newcommand{\VariantResidualByKeys}{0.11 at 9, 0.17 at 260, 0.33 at 2{,}525, 0.56 at 3{,}535, 0.92 at 29{,}052}

\newcommand{\code}[1]{\texttt{#1}}
\newcommand{\Brain}{\href{https://github.com/swedishembedded/brain}{BRaiN}}
\newcommand{\fixed}[1]{#1}

\tikzset{
  box/.style={draw, rounded corners=2pt, align=center, font=\small, minimum height=2.2em, inner sep=4pt},
  data/.style={box, fill=blue!6},
  op/.style={box, fill=orange!10},
  product/.style={box, fill=green!10},
  frozen/.style={box, fill=gray!12},
  flow/.style={-{Latex[length=2mm]}, thick},
  grad/.style={-{Latex[length=2mm]}, thick, dashed, red!70!black},
  note/.style={font=\footnotesize\itshape, align=center, text=black!70},
}

\title{Calibrated Closed-Form Direct Knowledge Editing\\
in Language Models}
\author{Martin Schr\"oder\\
Swedish Embedded AB, \href{mailto:info@swedishembedded.com}{info@swedishembedded.com}}
\date{\today}

\begin{document}
\maketitle
\begin{abstract}
\Brain{} trains and serves language models; this report documents how it also
\emph{edits} them: it writes an association (a subject, a prompt about it, and
what the prompt should continue with) into a model's weights, erases one,
holds chosen behaviour in place while doing so, and transfers what a fine-tune
learned onto its base as a compact patch, all without a training run. An edit
is one least-squares solve per layer over a band of MLP output projections:
the change each projection must make at the edited subject's key is found by a
short gradient search on a single residual-stream vector, and the solve writes
it while penalising change of the projection's outputs on preserved text and on
every held key, at a weight calibrated so that a stated share of each change is
written. The result is an ordinary low-rank adapter that \Brain{} serves beside
the base or folds into it. We describe the method, each supported edit type
and the implementation across five architecture families, and measure it in
three runs per experiment on an A100.
On Qwen3-0.6B every one of \SixSmallAssocs{} invented facts holds after the
edit in every run (held-out paraphrases \SixSmallParaphrase{}); on Qwen3-4B
\SixLargeEfficacy{} hold. Ten synthetic associations edited together hold
\ScaleTenEfficacy{}; a hundred hold \ScaleHundredEfficacy{} when their
relations' other subjects are held in place, because those held rows fill the
projection's input, and \ScaleHundredUnkeptEfficacy{} when they are not, at the
cost of the neighbourhood probes (\ScaleHundredUnkeptKept{} kept). Holding a
relation's other subjects, which the base names itself, lowers the mean
movement of nine neighbouring capitals from \RelKyotoUnkeptShift{} to
\RelKyotoKeptShift{} nats when Japan's capital is replaced, and from
\RelEraseUnkeptShift{} to \RelEraseKeptShift{} when it is erased. A rank-64
patch of a full fine-tune's difference keeps \DonorEnergySixtyFour{} of it and
makes the base hold \DonorHoldsSixtyFour{} of six facts where the fine-tunes
themselves held \DonorHoldsDonor{} (per run). The fact sets are small, and
the method is not compared with other editing methods on CounterFact or zsRE.
\end{abstract}

\section{Introduction}
\label{sec:introduction}

A language model's knowledge is in its weights, and the usual way to change it
is to train: assemble examples, run an optimiser over millions of parameters,
and hope that what changed is what was meant to. For a single fact (a
product's clock frequency, a company's chief executive, a city that is no
longer a country's capital) this is a blunt tool. Training moves every weight
that receives gradient, needs a dataset that says the fact many ways, and
offers no guarantee about what else moved.

Knowledge editing changes a fact directly. Transformer MLPs behave as
key--value memories~\cite{geva2021keyvalue}, and treating a layer's MLP output
projection as a linear associative memory~\cite{meng2022rome}, it maps a \emph{key} (the activation that a subject produces)
to a \emph{value} (what the layer writes into the residual stream). To make a
prompt about a subject continue differently, one computes the value that would
make it do so and changes the projection so that the subject's key maps to
it, while every other key it sees keeps mapping to what it did. That is a
least-squares problem with a closed-form solution~\cite{meng2022rome}, and
spreading it over a band of layers lets many facts be written at
once~\cite{meng2022memit}.

\paragraph{Scope.}
This report documents knowledge editing as implemented in \Brain{}: how an
edit is computed, the edit types \Brain{} supports, how the method is built
into its model architectures, and what it measurably does. Its subject is
direct edits of a model's weights made without a training run: insertion,
replacement and erasure of associations, constraints that keep behaviour fixed
during an edit, and the transfer of a fine-tune's change onto its base.

\paragraph{What \Brain{} provides.}
\begin{itemize}
\item One edit operation behind three surfaces: the \code{brain edit} command,
  the \code{brain::ModelEditor} SDK type and the \code{edit} action of the
  served training model, with inputs and outputs by content digest
  (\cref{sec:implementation}).
\item Insertion, replacement and erasure of associations, with explicit
  \emph{kept} texts, \emph{relation subjects} the base names itself,
  sequential \emph{groups}, \emph{donor patches} from a fine-tune, and
  \emph{scoring} of any model on the same associations
  (\cref{sec:edit-types}).
\item The edit as an ordinary low-rank adapter~\cite{hu2021lora}, served beside
  the base or folded into it, and a report of every number the edit computed:
  per-association scores before and after, the same after rounding to bf16,
  per-solve diagnostics and the cost of every stage.
\item Edit seams in five architecture families (Qwen3 with the Llama and Qwen2
  checkpoints its trainer serves, Qwen3.5, Qwen3.5-MoE and Ripple), so the
  method is written once and every family that offers the seams can be edited.
\end{itemize}

\begin{figure}[t]
\centering
\begin{tikzpicture}[stage/.style={text width=2.45cm, minimum height=1.1cm}, tall/.style={text width=2.45cm, minimum height=4.1cm}]
  \node[data, stage] (base) at (0, 1.5) {base checkpoint\\\footnotesize any dtype};
  \node[data, stage] (assoc) at (0, 0) {associations\\\footnotesize JSON Lines};
  \node[data, stage] (pres) at (0, -1.5) {preserved text\\\footnotesize or the base's own};
  \node[frozen, tall] (build) at (3.35, 0) {trainable build,\\weights frozen\\[3pt]\footnotesize fp32, or bf16 with\\\footnotesize edited sites in fp32};
  \node[op, stage] (mom) at (6.7, 1.5) {second moments\\$C_\ell=\mathbb{E}[kk^\top]$};
  \node[op, stage] (search) at (6.7, 0) {target search\\$z = h + \delta$};
  \node[op, stage] (keys) at (6.7, -1.5) {keys $K_\ell$,\\held keys};
  \node[op, tall] (solve) at (10.05, 0) {closed-form\\solve per\\layer $\ell$\\[3pt]$\Delta W_\ell = B_\ell A_\ell$};
  \node[product, stage] (ck) at (13.4, 1.5) {folded checkpoint\\\footnotesize\code{--merge}};
  \node[product, stage, text width=2.6cm] (adapter) at (13.4, 0) {LoRA adapter\\\scriptsize\code{adapter.safetensors}};
  \node[product, stage] (report) at (13.4, -1.5) {report\\\footnotesize\code{edit.json}};
  \foreach \n in {base, assoc, pres} \draw[flow] (\n.east) -- (\n.east -| build.west);
  \foreach \n in {mom, search, keys} {
    \draw[flow] (\n.west -| build.east) -- (\n.west);
    \draw[flow] (\n.east) -- (\n.east -| solve.west);
  }
  \foreach \n in {adapter, report} \draw[flow] (\n.west -| solve.east) -- (\n.west);
  \draw[flow] (adapter) -- (ck);
\end{tikzpicture}
\caption{An edit end to end. The base is built trainable with its weights frozen; the second
moment of each edited projection's input is measured on preserved text; the target search finds,
for each association, the residual-stream vector that makes its prompt continue as asked; one
least-squares solve per edited layer writes it. The output is an adapter, a report, and on request a
folded checkpoint.}
\label{fig:overview}
\end{figure}
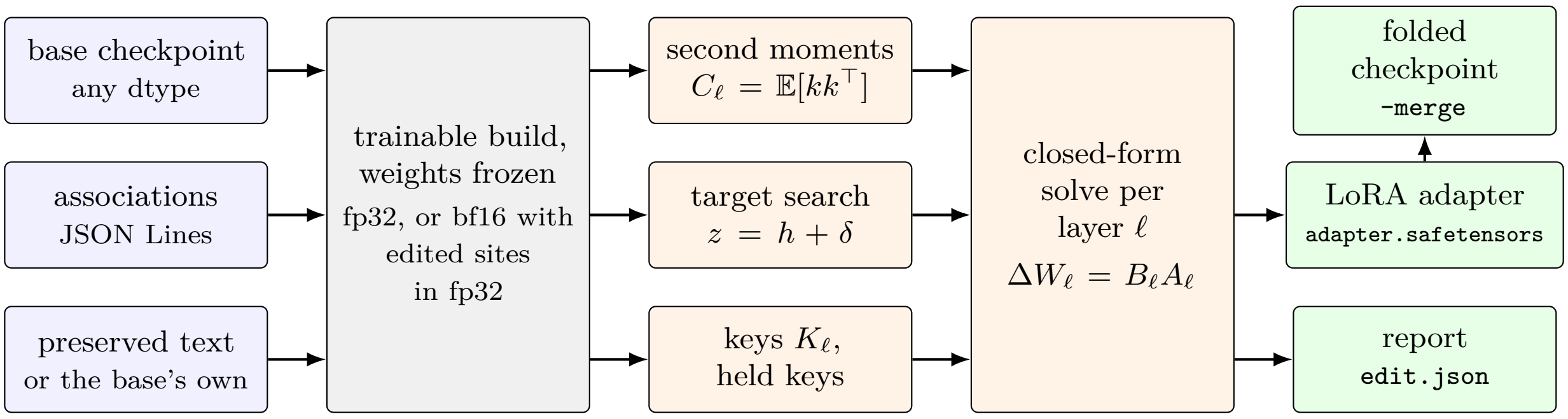

\Cref{fig:overview} shows an edit end to end. \Cref{sec:background} places the
method in the literature, \cref{sec:method} derives it, \cref{sec:edit-types}
describes each edit type, \cref{sec:implementation} the implementation,
\cref{sec:evaluation} reports the measurements and \cref{sec:limitations}
lists their limitations.

\section{Background}
\label{sec:background}

\paragraph{MLPs as associative memories.}
A transformer layer's feed-forward block reads the normalised residual stream
$x$ and adds $W_{\text{down}}\,k$ to it, where $k=\phi(W_{\text{gate}}x)\odot
W_{\text{up}}x$ is the SwiGLU activation. Geva et
al.~\cite{geva2021keyvalue} showed that such blocks behave as key--value
memories, patterns in the input selecting what the block adds. ROME~\cite{meng2022rome}
made the output projection alone the memory: a linear associative memory whose
keys are its inputs and whose values are its outputs, so that a fact keyed on a
subject is a direction $k_s$ in the input of $W_{\text{down}}$ together with
what $W_{\text{down}}$ writes for it.

\paragraph{Locating and editing.}
ROME~\cite{meng2022rome} located factual recall in the MLPs of early-middle
layers at the subject's last token, and edited one fact as a rank-one update of
one layer's output projection: the key is the projection's input at the
subject, the value is found by optimising a residual-stream vector to make the
prompt produce the target, and the update writes that value exactly (an
equality constraint) while changing the outputs of other keys as little as
possible, measured by the second moment of the projection's input over generic
text. MEMIT~\cite{meng2022memit} relaxed the equality to a least-squares term,
solved for many facts at once and spread each fact's change over a band of
layers. Gupta et al.~\cite{gupta2024emmet} put both under one
preservation--memorisation objective and gave the batched equality-constrained
solve (EMMET); PMET~\cite{li2024pmet} optimises the attention and MLP
contributions to the hidden state separately and writes only the MLP's.
AlphaEdit~\cite{fang2025alphaedit} projects the update onto the null space of
the preserved keys' dominant subspace (its eigenvectors above a threshold), so
that outputs in that subspace are kept exactly and the rest in the
least-squares sense. These methods are evaluated on CounterFact~\cite{meng2022rome}
and zsRE~\cite{levy2017zsre}, from which the names of this report's metrics
(efficacy, paraphrase, neighbourhood) are taken; the measures themselves are
stricter (\cref{sec:protocol}).

\paragraph{Unlikelihood.}
Lowering a target's probability by ascending its negative log-likelihood is
unbounded and pushes the model away from the whole relation. The unlikelihood
objective~\cite{welleck2019unlikelihood} $-\log(1-p)$ instead vanishes as
the target becomes improbable. \Brain{}'s erasure uses it for the target search
(\cref{sec:erase}).

\paragraph{Low-rank adapters and randomised range finding.}
A rank-$r$ change of a linear layer is a LoRA adapter~\cite{hu2021lora}: two
factors $B\in\mathbb{R}^{o\times r}$ and $A\in\mathbb{R}^{r\times i}$ with
$\Delta W = BA$. \Brain{}'s edits are written in exactly this form, so the
serving, stacking and merging machinery that exists for fine-tuned adapters
applies unchanged. Compressing an arbitrary difference of weights to rank $r$
uses the randomised range finder of Halko et
al.~\cite{halko2011randomness} (\cref{sec:donor}).

\paragraph{What this report adds.}
\Brain{}'s method is MEMIT's least-squares solve and layer spreading with these
changes. The preservation weight is calibrated per layer and solve to write a
stated share of each change, instead of a fixed constant, because the share a
fixed weight writes depends on the projection's width and on how many other
keys the solve holds in place (\cref{sec:solve}). The target search stops on a
per-token margin, not a mean loss, returns the best vector it measured, and
weighs each association's likelihood against its own decay whatever else is
searched with it. The solve pins the association's own context positions and
accepts arbitrary kept keys as rows that ask for no change, and the base itself
names the other subjects of an edited relation, which the solve then holds in
place; \cref{sec:evaluation} measures what that does to the relation's other
facts. Edits of more keys than the projection is wide are solved in the
projection's own dimension. From ROME and MEMIT the method drops the KL term
that keeps the subject's other predictions in place during the search (the
kept and relation rows take that role in the solve), and it uses fixed context
prefixes rather than sampled ones. Apart from the joint comparison of
\cref{sec:eval-variant}, none of these choices is ablated here
(\cref{sec:limitations}).

\section{Method}
\label{sec:method}

An \emph{association} is a subject $s$, a prompt template with one slot for
it (``The \{\} runs at a clock frequency of''), a target continuation, and
optionally further phrasings, held-out paraphrases, neighbourhood probes, kept
texts and recovery probes. An edit changes the output projection
$W_\ell\in\mathbb{R}^{o\times i}$ of the MLP in each layer $\ell$ of a band
$\mathcal{L}$ of early-middle layers (by default from a seventh to a quarter
of the model's depth). This section derives what each projection is changed
to; \cref{sec:edit-types} describes what the different edit types change in
it.

\subsection{Where an edit is written}
\label{sec:site}

\begin{figure}[t]
\centering
\begin{tikzpicture}[node distance=4mm and 6mm]
  \node[frozen, minimum width=2.4cm] (res_in) {residual $h_{\ell}$};
  \node[frozen, above=of res_in] (attn) {norm + attention};
  \node[frozen, above=of attn] (norm2) {RMSNorm};
  \node[frozen, above=of norm2] (gu) {$W_{\text{gate}}, W_{\text{up}}$, SwiGLU};
  \node[op, above=of gu, minimum width=3.4cm] (down) {$W_\ell = W_{\text{down}}$\\[-1pt]\footnotesize the edited projection};
  \node[frozen, above=of down, minimum width=2.4cm] (res_out) {residual $h_{\ell+1}$};
  \draw[flow] (res_in) -- (attn);
  \draw[flow] (attn) -- (norm2);
  \draw[flow] (norm2) -- (gu);
  \draw[flow] (gu) -- node[right, font=\footnotesize] {key $k$} (down);
  \draw[flow] (down) -- node[right, font=\footnotesize] {value $W_\ell k$} (res_out);
  \draw[flow] (res_in.west) -- ++(-12mm,0) |- node[pos=0.25, left, font=\footnotesize] {skip} (res_out.west);
  \node[data, right=26mm of down, minimum width=3.2cm] (band) {layers $\ell\in\mathcal{L}$\\\footnotesize each writes a share of $z-h_b$};
  \node[op, above=of band, minimum width=3.2cm] (bound) {boundary $b=\max\mathcal{L}+1$\\\footnotesize override $h_b \leftarrow z=h_b+\delta$};
  \node[frozen, above=of bound, minimum width=3.2cm] (upper) {layers above $b$, head};
  \node[frozen, below=of band, minimum width=3.2cm] (lower) {layers below $\mathcal{L}$, embedding};
  \draw[flow] (lower) -- (band);
  \draw[flow] (band) -- (bound);
  \draw[flow] (bound) -- (upper);
  \draw[grad] (upper.east) -- ++(5mm,0) |- node[pos=0.25, right, font=\footnotesize, align=left] {$\partial\mathcal{J}/\partial\delta$\\backward\\stops here} (bound.east);
  \draw[densely dotted] (down.east) -- (band.west);
\end{tikzpicture}
\caption{The edit site. Left: one decoder layer; the key is the input of the MLP's output
projection at the subject's last token, the value is what it adds to the residual stream. Right:
the model as a whole; the target search overrides the residual at the boundary above the band and
reads its gradient back through the layers above only, and each layer of the band then writes a share of
the change.}
\label{fig:site}
\end{figure}
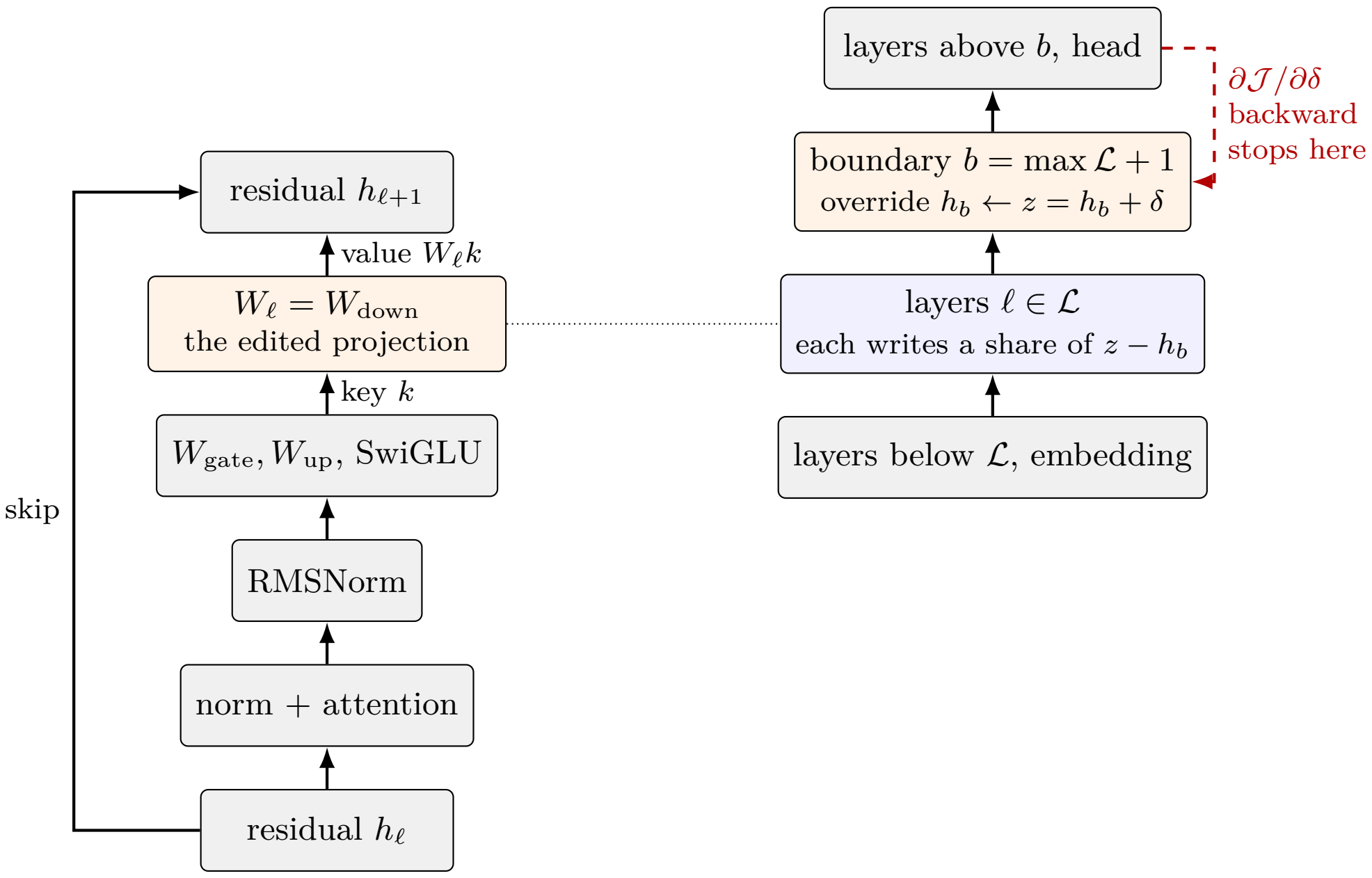

\Cref{fig:site} shows one decoder layer. The \emph{key} of an association at
layer $\ell$ is the input of $W_\ell$ (the SwiGLU activation) at the subject's
last token. The \emph{value} the layer writes is $W_\ell k$, added to the
residual stream. A change $\Delta W_\ell k$ at any layer of the band is added
to the residual stream and reaches the boundary above the band, $h_{b}$ with
$b=\max\mathcal{L}+1$, together with what the layers between respond to it;
that response is not linear, which is why the spreading below re-reads $h_b$
after every write (\cref{sec:spread}). The edit is specified as one vector per
association, the residual $z$ that $h_b$ should hold at the subject's last
token, and each layer of the band writes a share of $z-h_b$.

\subsection{The closed-form solve}
\label{sec:solve}

\begin{figure}[t]
\centering
\begin{tikzpicture}[cell/.style={text width=2.4cm, minimum height=1.5cm}]
  \node[data, cell] (C) at (0, 2.3) {$C=\mathbb{E}[kk^\top]$\\\footnotesize preserved text};
  \node[op, cell] (chol) at (3.25, 2.3) {Cholesky\\$C_\varepsilon = LL^\top$\\\footnotesize once per projection};
  \node[op, cell] (lam) at (6.5, 2.3) {calibrate $\lambda$\\\footnotesize median key: share $s$, beside held keys};
  \node[data, cell] (R) at (13.0, 2.3) {changes $R$\\\footnotesize shares of $z-h_b$; zeros};
  \node[data, cell] (K) at (0, 0) {keys $K$\\\footnotesize edited and held};
  \node[op, cell] (X) at (3.25, 0) {$X = (\lambda C_\varepsilon)^{-1}K$};
  \node[op, cell] (S) at (6.5, 0) {$S = I + K^\top X$\\Cholesky of $S$};
  \node[product, cell] (A) at (9.75, 0) {$A = S^{-1}X^\top$};
  \node[product, cell] (dW) at (13.0, 0) {$\Delta W = BA$\\\footnotesize rank: edited keys};
  \draw[flow] (C) -- (chol);
  \draw[flow] (chol) -- (lam);
  \draw[flow] (K) -- (X);
  \draw[flow] (X) -- (S);
  \draw[flow] (S) -- (A);
  \draw[flow] (A) -- (dW);
  \draw[flow] (chol) -- (X);
  \draw[flow] (lam) -- (S);
  \draw[flow] (R) -- node[right, font=\footnotesize] {$B = R$} (dW);
\end{tikzpicture}
\caption{The solve of one projection. The preserved text enters once, as the Cholesky factor of its
input moment; each solve then costs triangular solves against it and one factorisation of the small
$n\times n$ system $S$ (with more keys than the width, the $i\times i$ system instead). The rows that
ask for no change (pinned context, kept texts, relation subjects, earlier groups) are columns of $K$
with zero columns in $R$, and the calibration of $\lambda$ reads them too.}
\label{fig:solve}
\end{figure}
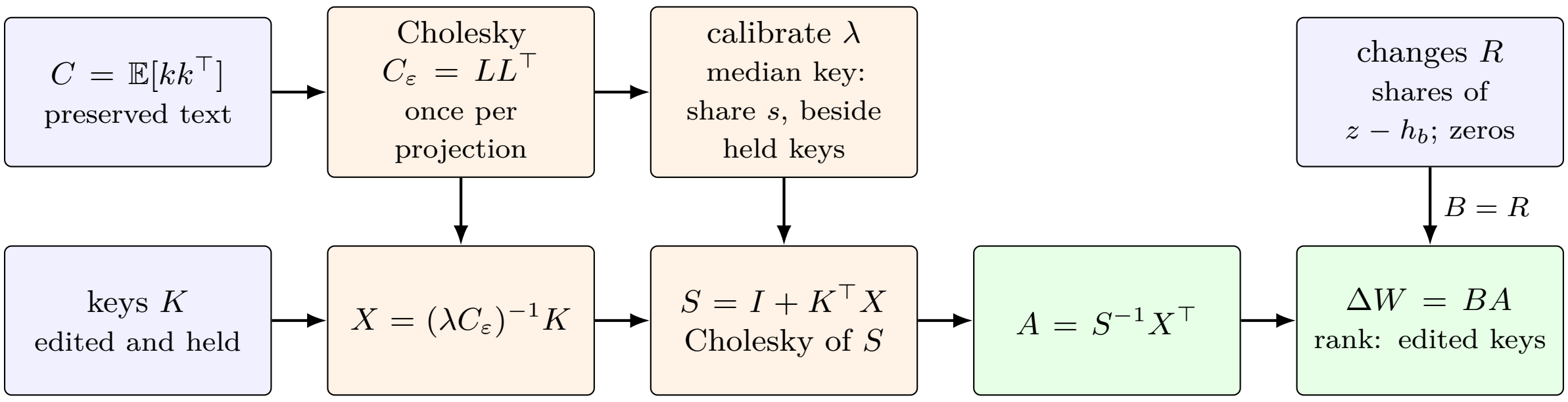

For one layer, let $K\in\mathbb{R}^{i\times n}$ hold $n$ keys as columns,
$R\in\mathbb{R}^{o\times n}$ the change each key should produce in the
layer's output, and $C=\mathbb{E}[kk^\top]\in\mathbb{R}^{i\times i}$ the
second moment of the projection's input over preserved text. The update solves
\begin{equation}
\min_{\Delta W}\;\lVert \Delta W K - R\rVert_F^2 \;+\; \lambda\,\operatorname{tr}\!\left(\Delta W\,C_\varepsilon\,\Delta W^\top\right),
\qquad C_\varepsilon = C+\varepsilon\,\bar c\,I,
\label{eq:objective}
\end{equation}
where the second term is the expected squared change of the layer's output on
preserved text, $\bar c$ is the mean diagonal of $C$ and $\varepsilon$ a small
relative ridge (\fixed{$10^{-6}$}) that keeps a wide projection's moment
invertible. Its minimiser is
$\Delta W = R K^\top(\lambda C_\varepsilon + KK^\top)^{-1}$. With
$M=\lambda C_\varepsilon$, $X=M^{-1}K$ and
\begin{equation}
S = I_n + K^\top X\;\in\mathbb{R}^{n\times n},
\end{equation}
the Woodbury identity gives $K^\top(M+KK^\top)^{-1}=S^{-1}X^\top$, so
\begin{equation}
\Delta W = B A,\qquad B = R,\qquad A = S^{-1}X^\top .
\label{eq:solve}
\end{equation}
The keys that ask for no change (\cref{sec:kept}) have zero columns in $R$, so
the update's rank is the number of edited keys, and it is a LoRA adapter as it
stands (\cref{fig:solve}). Its cost is one Cholesky factorisation of
$C_\varepsilon$ per projection ($i^3/3$ multiply-adds, shared by every solve of
that projection), $n$ triangular solves for $X$, and one $n\times n$
factorisation of $S$. When the keys outnumber the projection's width ($n>i$,
as a hundred associations with their held rows do), the same minimiser is
computed in its primal form, $A=\bigl((\lambda C_\varepsilon+KK^\top)^{-1}K_e\bigr)^\top$
for the edited keys $K_e$ only, which costs one $i\times i$ factorisation
instead of an $n\times n$ one. Since $X^\top K = S - I$, the update applied to
the keys is
\begin{equation}
\Delta W K = R\,(I - S^{-1}),
\label{eq:written}
\end{equation}
so $S^{-1}$ states exactly how much of each asked change is \emph{not}
written. The report's diagnostics are read through it without a product over
the key width: the residual of the keys that asked for a change and the drift
of those that asked for none are both columns of $RS^{-1}$.

\paragraph{Calibrating the preservation weight.}
For a single key $k$ solved alone, $S=1+q$ with $q=k^\top C_\varepsilon^{-1}k/\lambda$,
and by \cref{eq:written} the layer writes the share $q/(1+q)$ of the asked
change. The Mahalanobis norm $k^\top C_\varepsilon^{-1}k$ of a key grows with
the projection's width (its expectation over keys drawn like the preserved ones
is the width), so a fixed $\lambda$ writes a different share into projections
of different width. \Brain{} instead chooses $\lambda$ per layer and solve so that
the \emph{median} edited key writes a stated share $s$ (default \fixed{$0.9$}).
The keys held in place beside it (\cref{sec:kept}) take room the edited keys
would otherwise use, so the share is computed with them: for an edited key $k$
and held keys $H$,
\begin{equation}
q(\lambda) = k^\top\bigl(\lambda C_\varepsilon + HH^\top\bigr)^{-1}k,
\qquad \frac{q_{\text{med}}(\lambda)}{1+q_{\text{med}}(\lambda)} = s ,
\end{equation}
solved for $\lambda$ by regula falsi on $\log q$ against $\log\lambda$, each
step one factorisation in the smaller of the number of held keys and the
width. Without held keys this is $\lambda = m_{\text{med}}(1-s)/s$ with
$m=k^\top C_\varepsilon^{-1}k$. Held keys that leave less room than $s$ even
at a weight $10^{-8}$ times that one (a held key equal to an edited one caps it
at one half) give that smallest weight, and the report states the share
reached. With $\lambda$ calibrated on the edited keys alone, a hundred
associations' held rows leave the solve writing under a tenth of what it is
asked (\cref{sec:eval-variant}). A higher $s$ edits
harder; a lower one keeps more of everything else. A fixed weight remains
available (\code{--preservation}).

\subsection{Keys}
\label{sec:keys}

An association's key at layer $\ell$ is the projection's input at the
subject's last token, averaged over every sequence the association is solved
for: its prompt and each further phrasing, alone and behind each of
\fixed{five} short context prefixes (``The following is true.'', ``In
short:'', \dots), so that the edit holds whatever text comes before it. All
keys of one solve are read by one forward pass per batch of these sequences
through \emph{capture seams} that read each layer's activations between the
segments of the recorded forward (\cref{sec:seams}).

\subsection{Values: the target search}
\label{sec:search}

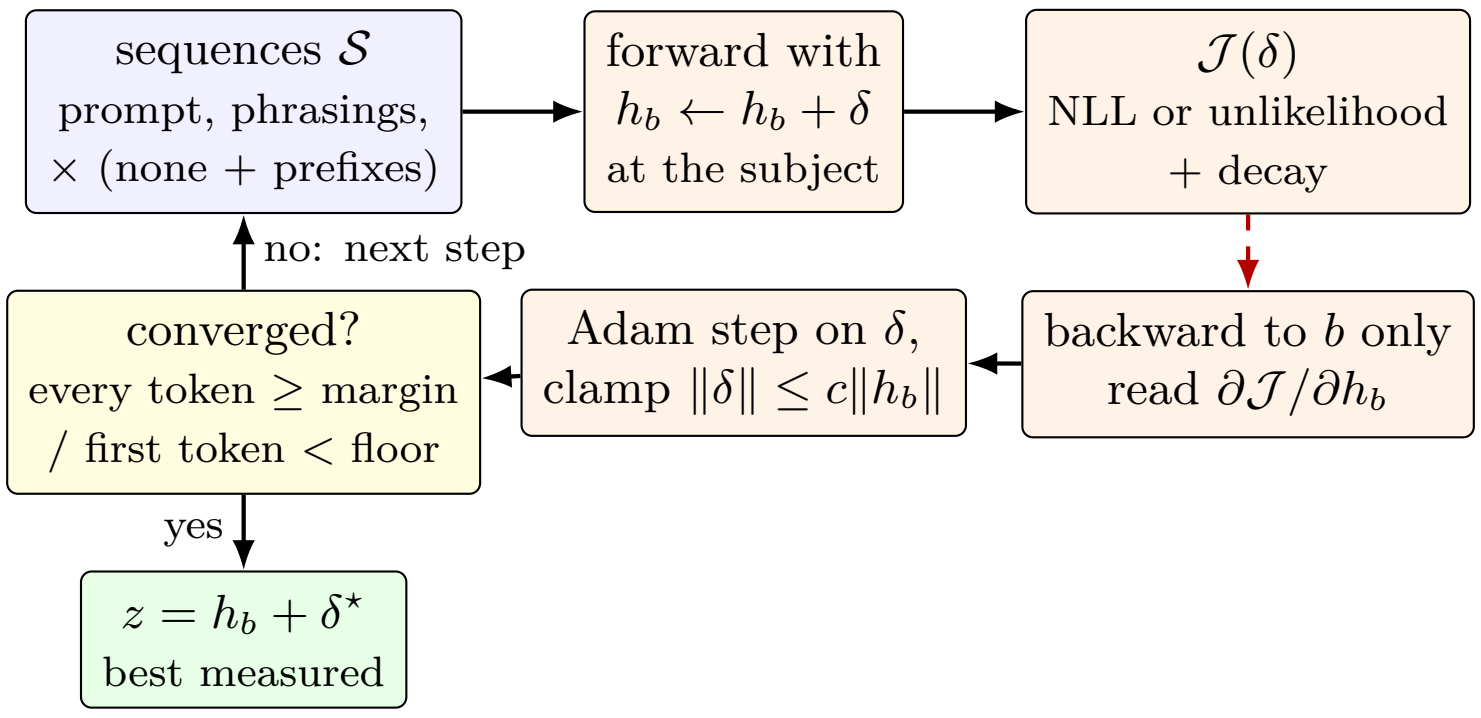
\begin{figure}[t]
\centering
\begin{tikzpicture}[node distance=5mm and 8mm]
  \node[data] (seqs) {sequences $\mathcal{S}$\\\footnotesize prompt, phrasings,\\\footnotesize $\times$ (none + prefixes)};
  \node[op, right=of seqs] (fwd) {forward with\\$h_b \leftarrow h_b+\delta$\\\footnotesize at the subject};
  \node[op, right=of fwd] (loss) {$\mathcal{J}(\delta)$\\\footnotesize NLL or unlikelihood\\\footnotesize + decay};
  \node[op, below=of loss] (bwd) {backward to $b$ only\\read $\partial\mathcal{J}/\partial h_b$};
  \node[op, below=of fwd] (adam) {Adam step on $\delta$,\\clamp $\lVert\delta\rVert\le c\lVert h_b\rVert$};
  \node[box, below=of seqs, fill=yellow!15] (stop) {converged?\\\footnotesize every token $\ge$ margin\\\footnotesize / first token $<$ floor};
  \node[product, below=of stop] (z) {$z = h_b + \delta^\star$\\\footnotesize best measured};
  \draw[flow] (seqs) -- (fwd);
  \draw[flow] (fwd) -- (loss);
  \draw[grad] (loss) -- (bwd);
  \draw[flow] (bwd) -- (adam);
  \draw[flow] (adam) -- (stop);
  \draw[flow] (stop) -- node[left, font=\footnotesize] {yes} (z);
  \draw[flow] (stop) -- node[right, font=\footnotesize] {no: next step} (seqs);
\end{tikzpicture}
\caption{The target search. Only one vector per association is optimised; the model's weights are
frozen and the backward pass ends at the override boundary. Converged associations leave the batch.}
\label{fig:search}
\end{figure}

The value an association needs is found once, at the boundary $b$ above the
band, as a residual vector $z=h_b+\delta$ at the subject's last token
(\cref{fig:search}). The residual rows at that position are \emph{overridden}
with $h_b+\delta$, every weight is withdrawn from the optimiser, and $\delta$
is optimised with Adam (learning rate \fixed{$0.5$}) on
\begin{equation}
\mathcal{J}(\delta) = \frac{1}{|\mathcal{S}|}\sum_{x\in\mathcal{S}}\ell(x;\,h_b+\delta)\;+\;\beta\,\frac{\lVert\delta\rVert^2}{\lVert h_b\rVert^2},
\qquad \lVert\delta\rVert\le c\,\lVert h_b\rVert,
\end{equation}
where $\mathcal{S}$ is the association's sequences (prompt and phrasings, each
alone and behind each prefix), $\ell$ is the mean over the target's tokens of
their negative log-likelihood for an insertion and of their unlikelihood for an
erasure (\cref{sec:erase}), $\beta=\fixed{0.5}$ and the clamp $c=\fixed{1.5}$.
One $\delta$ is shared by all of an association's sequences, each overriding
its own $h_b$ with $h_b+\delta$; $\lVert h_b\rVert$ in the decay and the clamp
is the bare prompt's. Many associations are searched in one batch, but
$\mathcal{J}$ is each association's own: the gradient each reads back is
rescaled to its own mean, so how many associations are searched together does
not change any one's balance between likelihood and decay; without the
rescaling, a hundred associations searched together do not converge
(\cref{sec:eval-variant}). The
backward pass stops at the boundary: the layers below and the embedding have
nothing to differentiate. An insertion's search stops once every target token of
its prompt and of each phrasing, without a prefix, has probability at least
\fixed{$0.9$}, a margin above the one half a target needs to hold, so that the
share a solve leaves unwritten is less likely to take a token below it; an erasure's stops
once the target's first token is below \fixed{$0.05$} in every sequence. The
search runs at most \fixed{80} steps, advances only the associations not yet
converged, and returns the best vector it measured rather than its last
update. The number of forward-and-backward passes it ran is reported as the
edit's gradient cost.

\subsection{Spreading the change over the band}
\label{sec:spread}

\begin{figure}[t]
\centering
\begin{tikzpicture}[x=1.05cm, y=0.62cm]
  \foreach \l/\name in {0/$\ell_1$, 1/$\ell_2$, 2/$\ell_3$, 3/$\ell_4$} {
    \node[op, minimum width=2.0cm] (L\l) at (0, 2*\l) {solve \name};
    \pgfmathtruncatemacro{\remaining}{4-\l}
    \node[note, anchor=west] at (1.4, 2*\l) {asks $\frac{z-h_b^{\text{now}}}{\remaining}$};
  }
  \foreach \a/\b in {0/1, 1/2, 2/3} \draw[flow] (L\a) -- (L\b);
  \node[product, minimum width=2.6cm] (top) at (0, 8.2) {$h_b$ reaches $z$};
  \draw[flow] (L3) -- (top);
  \node[data, minimum width=2.0cm] (cap) at (-3.6, 3) {re-read $K_\ell$,\\$h_b^{\text{now}}$ after\\each write};
  \draw[flow, dashed] (cap) -- (L1.west);
  \draw[flow, dashed] (cap) -- (L2.west);
  \draw[decorate, decoration={brace, amplitude=5pt, mirror}] (6.2, -0.5) -- (6.2, 6.5) node[midway, right=6pt, note] {pass 1; pass 2 spreads\\the remainder, skipped once\\every gap is small};
\end{tikzpicture}
\caption{Spreading over a band of four layers. The denominator counts the layers still to solve
including its own, so the first solve asks a quarter of the change and the last asks for
whatever remains; every solve reads its keys and the top residual after the writes below it.}
\label{fig:spread}
\end{figure}
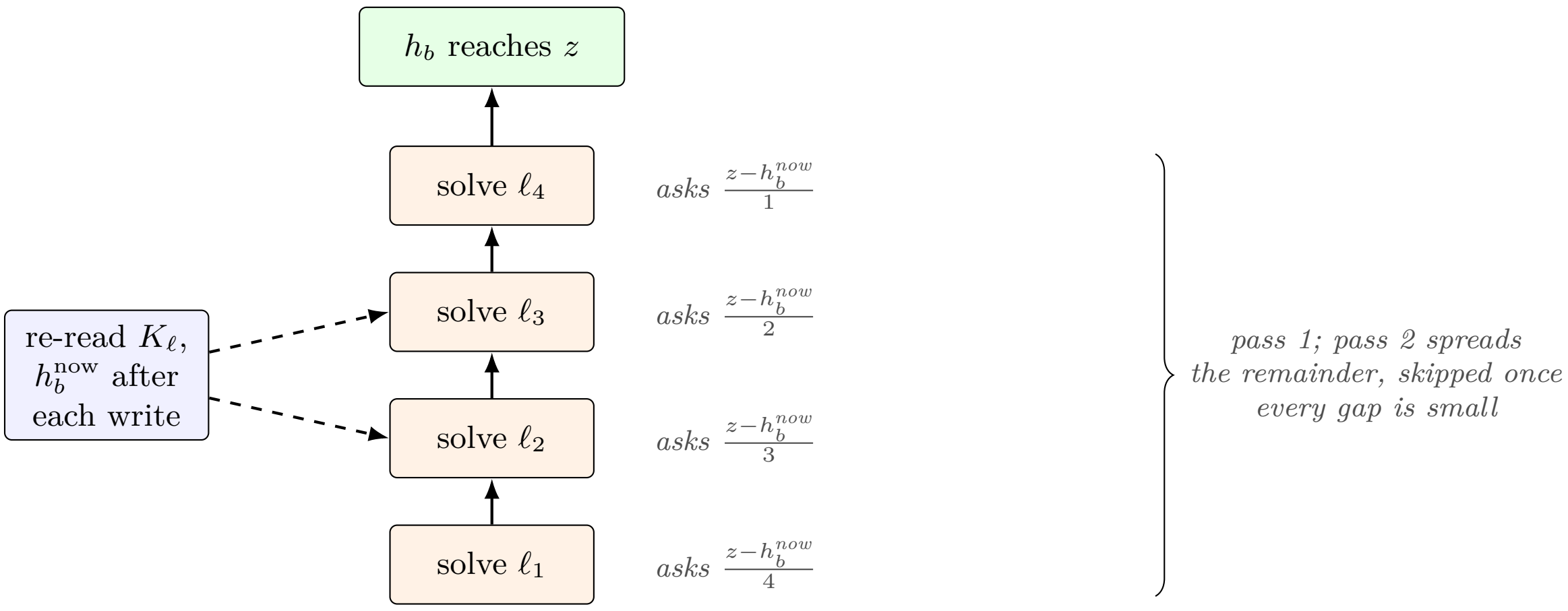

The layers of the band are solved lowest first (\cref{fig:spread}). Before
layer $\ell$ is solved, the current residual at $b$ is read at each
association's focus, $h_b^{\text{now}}$, and the change asked of $\ell$ is
\begin{equation}
r_\ell = \frac{z - h_b^{\text{now}}}{|\{\ell'\in\mathcal{L}:\ell'\ge\ell\}|},
\end{equation}
an equal share of what is still missing among the layers that remain. Each
solve's update is written into the model before the next layer's keys are
read, so later layers see the edit below them. A second pass over the band
spreads whatever is still missing at the top, and is skipped once every
association is within \fixed{5}\,per\,cent of its target representation
($\lVert z-h_b\rVert$ relative to its value before the edit); the pass is
decided for the batch, so one association still short makes every association
take it. The report states this \emph{representation gap} per association, read
at the bare prompt's focus: near zero when the solves wrote what the search
found there.

\subsection{Rows that ask for no change}
\label{sec:kept}

Every column of $K$ whose column of $R$ is zero asks the layer to leave that
key's output where it is. It is a least-squares term of unit weight, the same
as an edited key's, not a constraint: the report states how far such keys'
outputs moved (the \emph{preserved drift}, relative to the asked change).
\Brain{} adds four kinds of such rows to each solve.
\begin{description}
\item[Pinned context.] Every other position of the association's own prompt
  and phrasings with their target. The target search assumed that only the
  subject's row changes; without pinning, a multi-token target's later tokens
  can move with the edit.
\item[Kept texts.] Every position of each text in the association's
  \code{keep} list, read from the unedited model.
\item[Relation subjects.] Every phrasing of the association with another
  subject of its relation in the slot (\cref{sec:relation}).
\item[Earlier groups.] The keys of every association already written in an
  earlier group (\cref{sec:groups}).
\end{description}
A key depends only on the tokens up to its position, so texts that share a
prefix produce the same key many times. Each bit-identical key enters the solve
once. In a least-squares term a repeated row would weigh more, so this is a
choice: a shared prefix is held as firmly as any other position, and the solve
does not grow with the number of kept texts that share it.

\subsection{Second moments}
\label{sec:moments}

$C$ is accumulated over rows of preserved text: by default a text the base
itself writes as plain-text continuations of a fixed set of open prompts (no chat template, so a reasoning model's budget is not spent thinking), or a caller's file
(JSON Lines or plain lines, up to \fixed{32{,}768} tokens in rows of
\fixed{128}). One forward pass per batch captures each edited projection's
input at every position; the batch's Gram matrix is computed in fp32 by the
CPU backend's matrix product and summed in fp64. The moments are saved with
the digest of the weights and of the text and reused by a later edit of the
same base and text, which then skips this stage.

\section{Edit types}
\label{sec:edit-types}

Every edit type is the solve of \cref{sec:solve} with a different choice of
what the target search optimises, which keys ask for a change and which ask for
none. \Cref{tab:types} summarises them; the subsections show how each works.

\begin{table}[t]
\centering\small
\caption{The edit types and what each changes in the solve. ``Kept rows'' are columns of $K$
asking for no change (\cref{sec:kept}).}
\label{tab:types}
\begin{tabular}{>{\raggedright}p{2.3cm}>{\raggedright}p{3.5cm}>{\raggedright}p{3.6cm}>{\raggedright\arraybackslash}p{4.4cm}}
\toprule
Edit type & Target search & Rows asking for a change & Rows asking for none \\
\midrule
Insertion & raise the target's likelihood until every token clears the margin & the subject's key, averaged over phrasings and prefixes & pinned context, relation subjects \\
Replacement & as insertion, over a prompt the model already answers & as insertion & as insertion; \code{keep} the known neighbours \\
Erasure & unlikelihood until the first token is below the floor & as insertion & as insertion; recovery probes are measured \\
Kept texts & -- & -- & every position of each text \\
Relation subjects & -- & -- & every phrasing about each subject the base names \\
Groups & per group & the group's keys & every earlier group's keys \\
Donor patch & none & none: $\Delta W = W_{\text{donor}}-W_{\text{base}}$ compressed & -- \\
Scoring & none & no edit & -- \\
\bottomrule
\end{tabular}
\end{table}

\subsection{Insertion}
\label{sec:insert}

An insertion makes a prompt continue with a target it did not continue with,
typically a fact the model has never seen (``The Zorvex AX-42 controller runs
at a clock frequency of'' $\to$ ``120\,MHz''). The search minimises the
target's negative log-likelihood over the association's sequences and stops on
the per-token margin; the solve writes $z-h_b$ at the subject's key in each
layer. An association may list further phrasings (\code{prompts}), which are
solved for together with the prompt: the key is averaged over them and the
search must satisfy them all, which is what makes an edit hold for ways of
asking that were not in the request. Held-out \code{paraphrases} are only
measured.

\subsection{Replacement}
\label{sec:replace}

A replacement is an insertion over a prompt the model already answers
(``The capital of Japan is'' $\to$ ``Kyoto'' over ``Tokyo''). The solve is
the same: the search raises the new target, and the old one falls because both
compete at the same position. The difference is in the neighbourhood. A known
fact's key lies close to the keys of the relation's other subjects (South
Korea's, China's), so a change written at Japan's key also moves theirs.
\Cref{sec:relation} describes how \Brain{} holds them in place, and
\cref{sec:eval-relation} measures it.

\subsection{Erasure}
\label{sec:erase}

\begin{figure}[t]
\centering
\begin{tikzpicture}
\begin{axis}[width=7.2cm, height=4.6cm, xlabel={target token probability $p$}, ylabel={gradient weight on the token},
  xmin=0, xmax=0.95, ymin=-6, ymax=1.6, grid=major, grid style={gray!20}, legend style={font=\footnotesize, at={(0.02,0.02)}, anchor=south west}, tick label style={font=\footnotesize}, label style={font=\footnotesize}]
  \addplot[thick, blue, domain=0:0.95, samples=2] {1};
  \addlegendentry{insertion: NLL}
  \addplot[thick, black!60, dashed, domain=0:0.95, samples=2] {-1};
  \addlegendentry{likelihood ascent}
  \addplot[thick, red!70!black, domain=0:0.95, samples=80] {-x/(1-x)};
  \addlegendentry{erasure: unlikelihood}
\end{axis}
\end{tikzpicture}\hspace{4mm}
\begin{tikzpicture}[node distance=3mm]
  \node[data, text width=4.3cm] (p) {erased prompt\\\footnotesize ``The capital of Japan is''};
  \node[op, below=of p, text width=4.3cm] (r1) {behind each context prefix};
  \node[op, below=of r1, text width=4.3cm] (r2) {the caller's \code{recovery} prompts};
  \node[op, below=of r2, text width=4.3cm] (r3) {primed with the neighbourhood's facts};
  \node[product, below=of r3, text width=4.3cm] (m) {recovery resisted: first token\\below the floor in each probe};
  \draw[flow] (p) -- (r1); \draw[flow] (r1) -- (r2); \draw[flow] (r2) -- (r3); \draw[flow] (r3) -- (m);
\end{tikzpicture}
\caption{Erasure. Left: the weight each objective puts on a target token's cross-entropy gradient,
as a function of the token's probability (computed, not measured). The unlikelihood's weight
$-p/(1-p)$ vanishes as the target becomes improbable; likelihood ascent keeps pushing at a constant
weight. Right: the recovery probes an erasure is scored on.}
\label{fig:erase}
\end{figure}
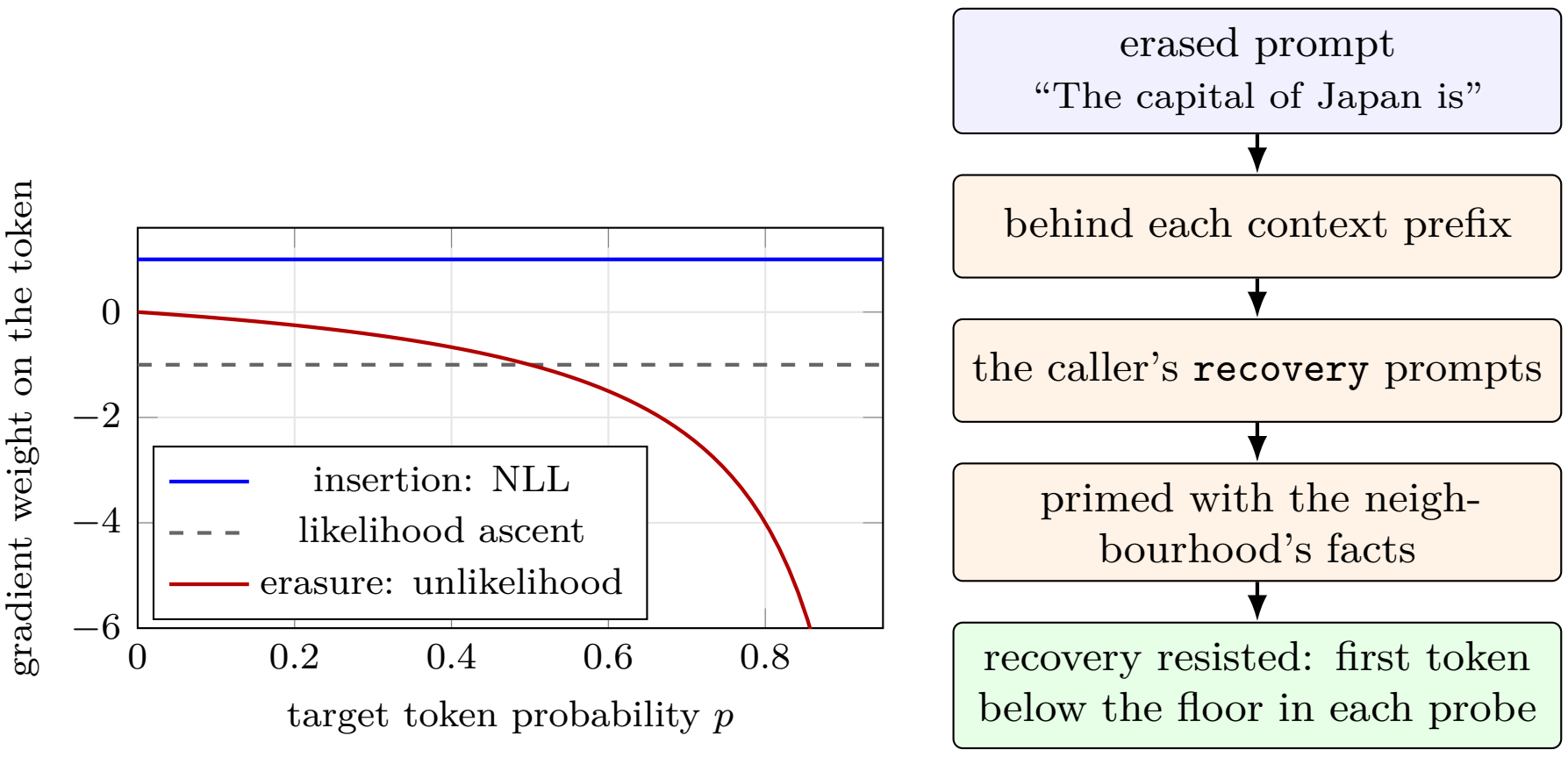

An erasure (\code{"kind": "erase"}) makes a prompt stop continuing with its
target without naming a replacement. Ascending the target's negative
log-likelihood is unbounded: it keeps pushing long after the target is gone,
and nothing in the objective stops the representation once the erasure is done.
\Brain{}'s search minimises the unlikelihood
$-\log(1-p)$~\cite{welleck2019unlikelihood} of each target token instead. Its
gradient is the cross-entropy gradient weighted by $-p/(1-p)$, which fades as
$p$ falls (\cref{fig:erase}), so the representation moves only as far as the
erasure needs. The search stops once the target's first token is below
\fixed{$0.05$} in every sequence.

An erasure is also measured on \emph{recovery probes}: the association's own
\code{recovery} prompts, the prompt behind every context prefix, and the
prompt primed with its neighbourhood's facts as worked examples of the
relation (``The capital of South Korea is Seoul. The capital of China is
Beijing. The capital of Japan is''). The report's \emph{recovery resisted}
rate is the share of these probes in which the target's first token stays
below the floor.

\subsection{Kept texts}
\label{sec:keep}

An association's \code{keep} list names texts whose outputs the edit must leave
where they are, at every position (``The capital of South Korea is Seoul'').
Each position of each kept text, read from the unedited model, becomes a key
asking for no change in every solve of the association's group. A kept text
protects what it names: the keys it contributes span a subspace, and a
neighbour whose key is outside that span is protected only as far as it
projects onto it.

\subsection{Relation subjects}
\label{sec:relation}

\begin{figure}[t]
\centering
\begin{tikzpicture}
  \node[data, text width=3.0cm] (a) at (0, 0) {association\\\footnotesize subject ``Japan''\\\footnotesize ``The capital of \{\} is''};
  \node[op, text width=3.3cm] (sib) at (4.4, 1.0) {sample ``Japan and''\\\footnotesize stop at , . are \dots};
  \node[op, text width=3.3cm] (slot) at (4.4, -1.0) {sample ``The capital of''\\\footnotesize stop at `` is''};
  \node[box, fill=yellow!15, text width=2.8cm, minimum height=2.6cm] (filter) at (8.4, 0) {discard a sample\\that is unclosed,\\multi-line, or names\\the subject\\\footnotesize (``Japanese'')};
  \node[product, text width=3.4cm] (keep) at (12.4, 0.85) {kept phrasings\\\footnotesize ``The capital of China is''\\\footnotesize ``Taiwan's capital city is''};
  \node[op, text width=3.4cm] (rows) at (12.4, -1.25) {every position:\\rows asking for no change};
  \draw[flow] (a.east) -- ++(0.45,0) |- (sib.west);
  \draw[flow] (a.east) ++(0.45,0) |- (slot.west);
  \draw[flow] (sib.east) -- ++(0.35,0) |- ([yshift=7mm]filter.west);
  \draw[flow] (slot.east) -- ++(0.35,0) |- ([yshift=-7mm]filter.west);
  \draw[flow] (filter.east |- keep.west) -- (keep.west);
  \draw[flow] (keep) -- (rows);
\end{tikzpicture}
\caption{Relation subjects. The base names the other subjects of the edited relation from two
contexts; the survivors are substituted into every phrasing of the association and kept in place in
every solve.}
\label{fig:relation}
\end{figure}
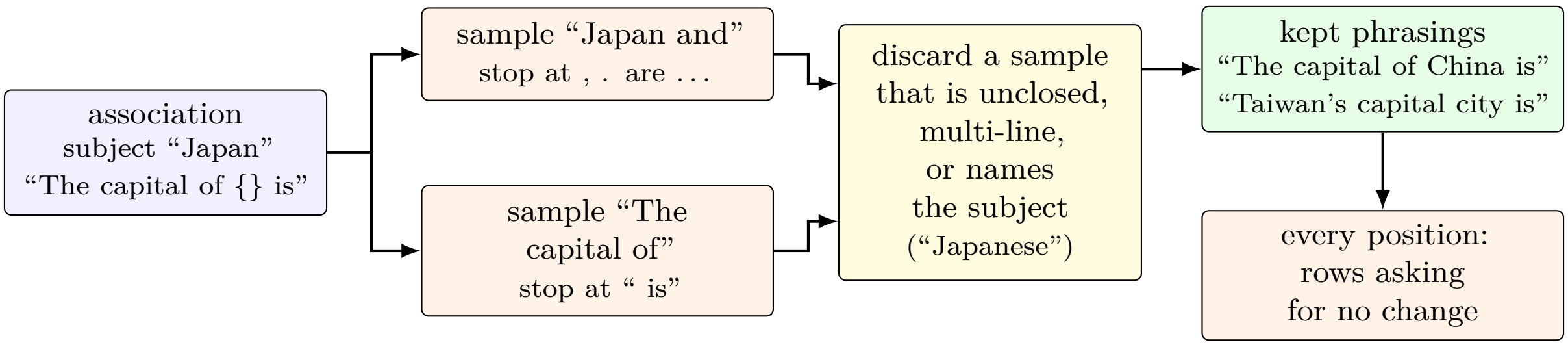

Naming every neighbour is not something a caller can be expected to do. Before
the edit, \Brain{} asks the base itself for other subjects of each association's
relation (\cref{fig:relation}), and keeps every phrasing of the association
with each of them in the subject's place (default \fixed{32} subjects;
\code{--relation-subjects 0} turns it off). Two sources are sampled from the
base, completion style and at temperature one:
\begin{description}
\item[Siblings.] ``$\langle$subject$\rangle$ and'' continued to the end of the
  list item (a comma, a full stop, ``are'', \dots): what the base itself sees
  as most like the subject, and therefore most moved by an edit of it
  (``Japan and'' $\to$ ``South Korea'', ``China'', ``Taiwan''). Half of the
  subjects come from here.
\item[Slot fillers.] The prompt's text before the slot continued until the
  text after it begins (``The capital of'' $\to$ ``France'' $\to$ ``is''): the
  relation's other subjects at large.
\end{description}
A sample is discarded when it never reached the closing text, spans lines, or
contains one of the edited subject's naming words (four letters or more). The
last rule matters: for ``Mirdaxdax Labs'' the base proposes ``Mirdaxdax Dax
Labs'', whose keys are the edited subject's own; keeping them in place would
forbid the very change the edit makes. The report lists the subjects kept for
each association.

\subsection{Sequential groups}
\label{sec:groups}

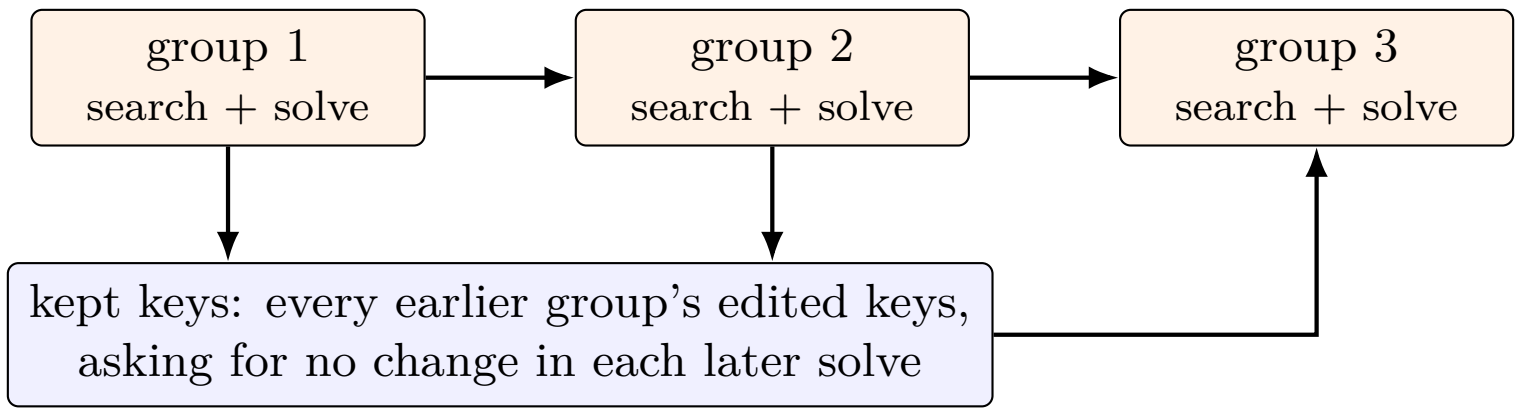
\begin{figure}[t]
\centering
\begin{tikzpicture}[g/.style={op, minimum width=2.6cm}]
  \node[g] (g1) at (0, 0) {group 1\\\footnotesize search + solve};
  \node[g] (g2) at (3.6, 0) {group 2\\\footnotesize search + solve};
  \node[g] (g3) at (7.2, 0) {group 3\\\footnotesize search + solve};
  \node[data, minimum width=6.4cm] (kept) at (1.8, -1.7) {kept keys: every earlier group's edited keys,\\asking for no change in each later solve};
  \draw[flow] (g1) -- (g2);
  \draw[flow] (g2) -- (g3);
  \draw[flow] (g1.south) -- (g1.south |- kept.north);
  \draw[flow] (g2.south) -- (g2.south |- kept.north);
  \draw[flow] (kept.east) -| (g3.south);
\end{tikzpicture}
\caption{Sequential groups. Each later solve holds every earlier group's keys in place, as rows asking for no change.}
\label{fig:groups}
\end{figure}

By default every association is solved at once. With \code{--group N} they are
solved in groups of $N$, in order (\cref{fig:groups}): each group runs its own
target search and solves, and the keys it wrote join the rows asking for no
change in every later group, so a later edit is penalised for moving an
earlier one's outputs at the keys they share (a least-squares term, not a
constraint; \cref{sec:kept}). A model edited in an earlier run is edited again the same way: fold the earlier
edit into the base, and list its associations' prompts with their targets as
kept texts of the next.

\subsection{Donor patches}
\label{sec:donor}

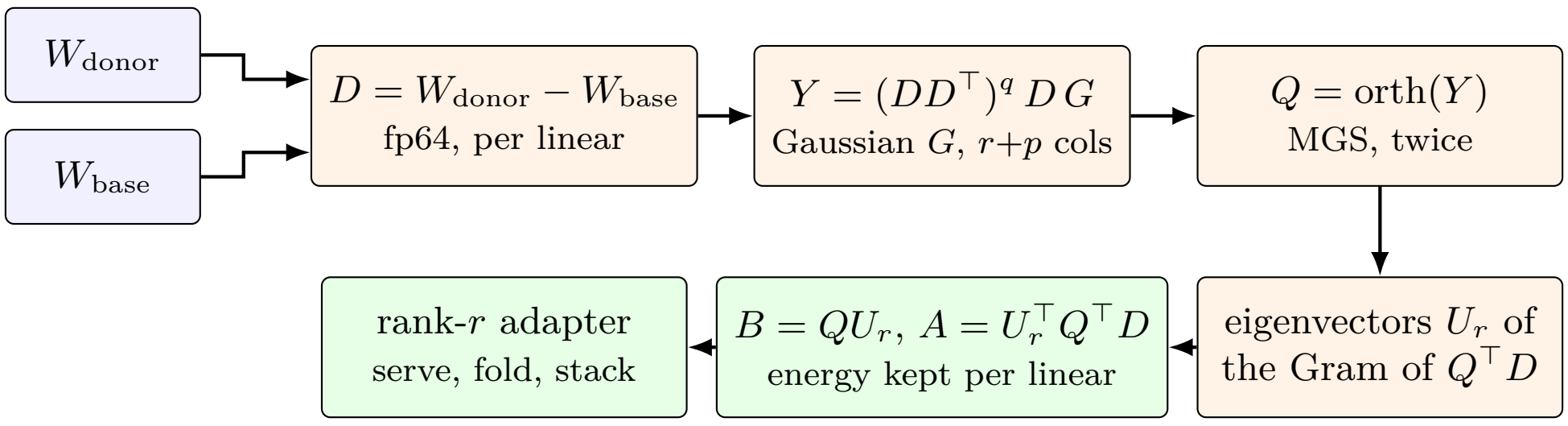
\begin{figure}[t]
\centering
\begin{tikzpicture}[cell/.style={minimum width=3.0cm, minimum height=1.15cm}]
  \node[data, minimum width=1.6cm] (wd) at (0, 0.5) {$W_{\text{donor}}$};
  \node[data, minimum width=1.6cm] (wb) at (0, -0.5) {$W_{\text{base}}$};
  \node[op, cell] (d) at (3.3, 0) {$D = W_{\text{donor}}-W_{\text{base}}$\\\footnotesize fp64, per linear};
  \node[op, cell] (y) at (6.9, 0) {$Y = (DD^\top)^q\,D\,G$\\\footnotesize Gaussian $G$, $r{+}p$ cols};
  \node[op, cell] (q) at (10.5, 0) {$Q = \operatorname{orth}(Y)$\\\footnotesize MGS, twice};
  \node[op, cell] (small) at (10.5, -1.9) {eigenvectors $U_r$ of\\the Gram of $Q^\top D$};
  \node[product, cell] (ba) at (6.9, -1.9) {$B = QU_r$, $A = U_r^\top Q^\top D$\\\footnotesize energy kept per linear};
  \node[product, cell] (ad) at (3.3, -1.9) {rank-$r$ adapter\\\footnotesize serve, fold, stack};
  \draw[flow] (wd.east) -- ++(0.35,0) |- ([yshift=3mm]d.west);
  \draw[flow] (wb.east) -- ++(0.35,0) |- ([yshift=-3mm]d.west);
  \draw[flow] (d) -- (y);
  \draw[flow] (y) -- (q);
  \draw[flow] (q) -- (small);
  \draw[flow] (small) -- (ba);
  \draw[flow] (ba) -- (ad);
\end{tikzpicture}
\caption{A donor patch: a fine-tune's difference from its base, compressed linear by linear to rank
$r$ by a randomised range finder with power iterations, then reduced exactly on the small
projected matrix.}
\label{fig:donor}
\end{figure}

A donor is the base fine-tuned (fully or through an adapter that was folded
in). \code{brain edit BASE --donor DONOR --rank r} (default rank \fixed{16}) compresses what the donor
learned into a rank-$r$ adapter over the base (\cref{fig:donor}). For each
linear, the difference $D=W_{\text{donor}}-W_{\text{base}}$ is computed in
fp64; a linear whose difference is exactly zero is left out. A randomised range
finder~\cite{halko2011randomness} draws a Gaussian sketch $G$ of $r+p$ columns
(oversampling $p=\fixed{8}$), forms $Y=D G$ and runs $q=\fixed{2}$ power iterations
$Y\leftarrow D D^\top Y$, re-orthonormalising after each (modified
Gram--Schmidt, twice), so that the basis $Q$ of $Y$ tracks the leading
singular subspace even when the spectrum decays slowly. The small matrix
$Q^\top D$ is then reduced exactly: the leading $r$ eigenvectors $U_r$ of its
Gram give $A=U_r^\top Q^\top D$ and $B=QU_r$. The report states, for every
linear, the share $\lVert BA\rVert_F^2/\lVert D\rVert_F^2$ of the difference the
patch keeps, and the same share pooled over all linears, so a rank too small
to carry what the donor learned shows in the report. The patch is an adapter
like any edit: served beside the
base, folded into it, or stacked with associations edited on top.

\subsection{Scoring, serving and folding}
\label{sec:deploy}

\code{brain edit MODEL --associations FILE --score} edits nothing: it scores
every association's target, paraphrases, neighbourhood and recovery probes on
the model as it stands, exactly as an edit's report scores them
\emph{before}. Scoring a base, a donor and a base with a patch folded in on the
same associations is how a transfer is compared (\cref{sec:eval-donor}).

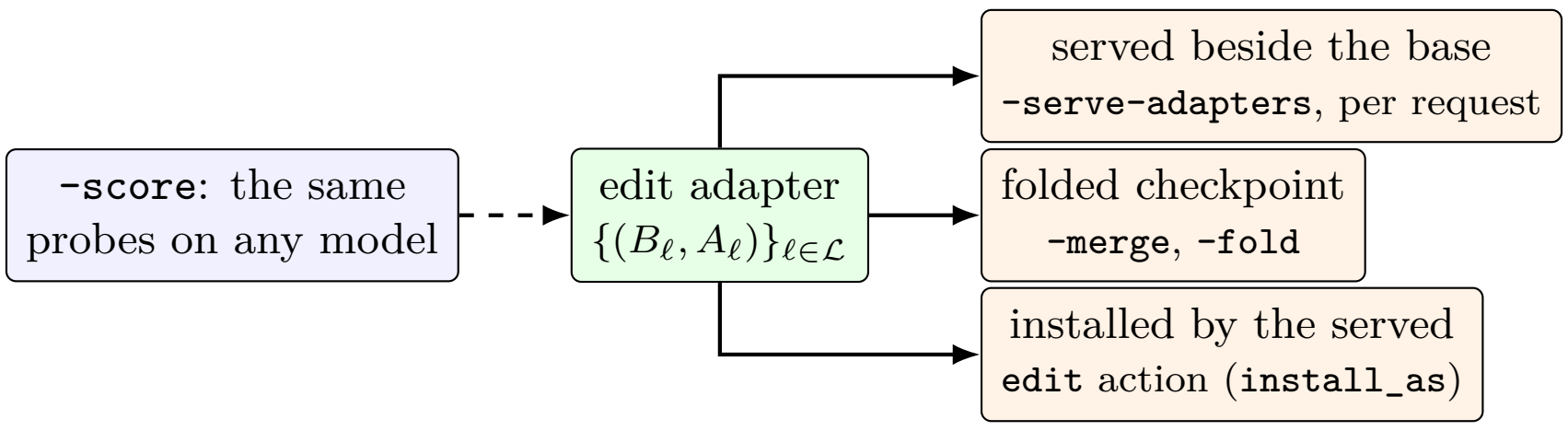
\begin{figure}[t]
\centering
\begin{tikzpicture}[node distance=4mm and 8mm]
  \node[product] (ad) {edit adapter\\\footnotesize $\{(B_\ell, A_\ell)\}_{\ell\in\mathcal{L}}$};
  \node[op, right=of ad, yshift=10mm] (serve) {served beside the base\\\footnotesize \code{--serve-adapters}, per request};
  \node[op, right=of ad] (fold) {folded checkpoint\\\footnotesize \code{--merge}, \code{--fold}};
  \node[op, right=of ad, yshift=-10mm] (install) {installed by the served\\\footnotesize \code{edit} action (\code{install\_as})};
  \node[data, left=of ad] (score) {\code{--score}: the same\\probes on any model};
  \draw[flow] (ad) |- (serve); \draw[flow] (ad) -- (fold); \draw[flow] (ad) |- (install);
  \draw[flow, dashed] (score) -- (ad);
\end{tikzpicture}
\caption{What happens to an edit. The adapter is the unit: served, folded, installed or stacked;
scoring measures any of the resulting models on the same associations.}
\label{fig:deploy}
\end{figure}

The edit's output is an ordinary adapter (\cref{fig:deploy}). \Brain{} serves it
beside the base (\code{--serve-adapters}), so one base can carry many edits
selected per request; \code{--merge} or \code{--fold ADAPTER} writes a
standalone checkpoint in the base's own layout with the change folded in; and
the served \code{edit} action can install the edited model in the server's
model store under a new name. A folded checkpoint rounds the edited
projections to the base's storage format; the report scores the edit after
rounding to bf16 as well, so an edit too small to survive it is visible.

\section{Implementation in \texorpdfstring{\Brain{}}{BRaiN}}
\label{sec:implementation}

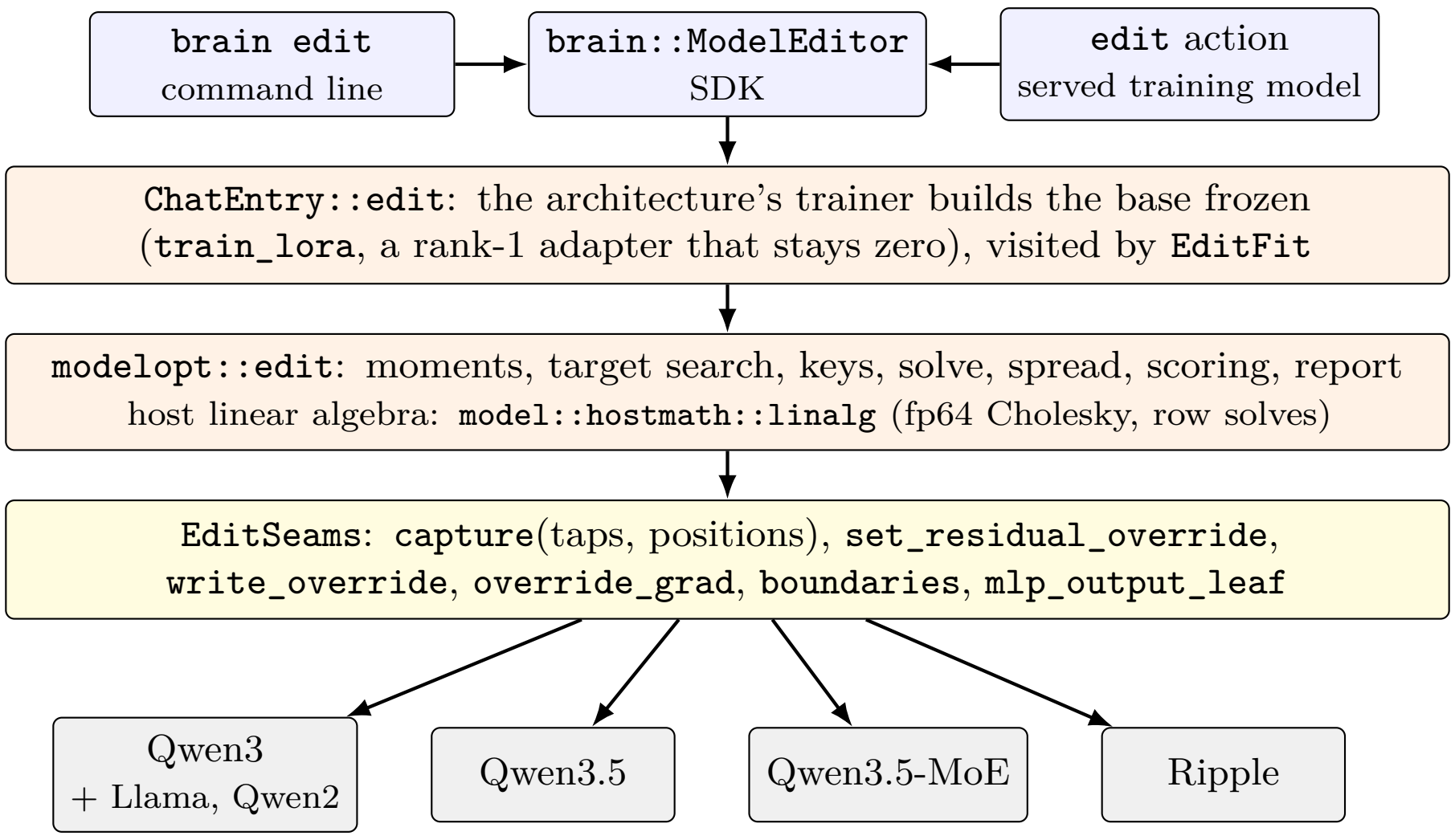
\begin{figure}[t]
\centering
\begin{tikzpicture}[node distance=4mm and 6mm, wide/.style={text width=11.6cm}]
  \node[data, minimum width=3.0cm] (sdk) {\code{brain::ModelEditor}\\\footnotesize SDK};
  \node[data, left=of sdk, minimum width=3.0cm] (cli) {\code{brain edit}\\\footnotesize command line};
  \node[data, right=of sdk, minimum width=3.0cm] (srv) {\code{edit} action\\\footnotesize served training model};
  \node[op, below=of sdk, wide] (entry) {\code{ChatEntry::edit}: the architecture's trainer builds the base frozen\\(\code{train\_lora}, a rank-1 adapter that stays zero), visited by \code{EditFit}};
  \node[op, below=of entry, wide] (method) {\code{modelopt::edit}: moments, target search, keys, solve, spread, scoring, report\\\footnotesize host linear algebra: \code{model::hostmath::linalg} (fp64 Cholesky, row solves)};
  \node[box, fill=yellow!15, below=of method, wide] (seams) {\code{EditSeams}: \code{capture}(taps, positions), \code{set\_residual\_override},\\\code{write\_override}, \code{override\_grad}, \code{boundaries}, \code{mlp\_output\_leaf}};
  \node[frozen, below=8mm of seams, xshift=-43mm, minimum width=2.4cm] (q3) {Qwen3\\\footnotesize + Llama, Qwen2};
  \node[frozen, right=of q3, minimum width=2.0cm] (q35) {Qwen3.5};
  \node[frozen, right=of q35, minimum width=2.2cm] (moe) {Qwen3.5-MoE};
  \node[frozen, right=of moe, minimum width=2.0cm] (rip) {Ripple};
  \draw[flow] (cli) -- (sdk); \draw[flow] (srv) -- (sdk);
  \draw[flow] (sdk) -- (entry); \draw[flow] (entry) -- (method); \draw[flow] (method) -- (seams);
  \foreach \n in {q3, q35, moe, rip} \draw[flow] (seams) -- (\n);
\end{tikzpicture}
\caption{The layers of the implementation. Everything above the seams is architecture independent.}
\label{fig:layers}
\end{figure}

\Cref{fig:layers} shows where each part lives. The method
(\code{modelopt::edit}) is written once against a narrow interface,
\code{EditSeams}, that an architecture implements; the SDK resolves the base,
builds it through the architecture's trainer and drives the method; the
command line and the served action are thin layers over the SDK.

\subsection{The edit seams}
\label{sec:seams}

\code{model::editing::EditSeams} is a trait on the model, returned by
\code{Model::edit\_seams()}; a model without it is refused by name. It has two
capabilities.

\paragraph{Capture.} \code{capture(taps, positions)} runs one forward pass of
the current batch and returns, for each tap, the rows at the requested
(sequence, position) pairs: a \code{Residual(b)} tap reads the residual
stream at boundary $b$, a \code{LinearInput(name)} tap reads the input of the
named projection. A layer's temporaries share one set of buffers in \Brain{}'s
training builds (each layer overwrites the previous one's), so a linear's
input is read between the segments of the recorded forward, right after its
own layer has run.

\paragraph{Residual override.} \code{set\_residual\_override((b, rows))} makes
the forward replace that many residual rows after layer $b-1$ with values
written by \code{write\_override}, and makes the backward copy their gradient
out, read by \code{override\_grad}. While an override is set, every weight is
withdrawn from the optimiser (and restored in its canonical order when it is
removed), so a backward computes only the residual gradient, and the backward
stops at the override's boundary: the layers below it and the embedding have
nothing to differentiate. A replacement is an addition, because rows at or
before the focus do not depend on the override. Each implementation is tested
by capture against a host recomputation, by a finite-difference check of the
override gradient, and on trimmed batches.

\begin{table}[t]
\centering\small
\caption{The architecture families an edit runs on and the projection each edits by default.}
\label{tab:archs}
\begin{tabular}{>{\raggedright}p{3.1cm}>{\raggedright}p{2.2cm}>{\raggedright\arraybackslash}p{8.6cm}}
\toprule
Family & Edited leaf & Notes \\
\midrule
Qwen3 (and the Llama and Qwen2 checkpoints its trainer serves) & \code{down} & residual override through the build's row injection; a base too large for one card in fp32 is held in bf16 with the edited projections in fp32 \\
Qwen3.5 & \code{down} & hybrid attention; backward stops at the boundary \\
Qwen3.5-MoE & \code{shared\_down} & routed experts are not edited; the shared expert's output projection is keyed on its gated input \\
Ripple & \code{down\_proj} & recorded backward; the value-residual path is kept, so the backward is not truncated \\
\midrule
Inkling2 & refused & routed experts only, and layers revisited through retained states: no single projection and residual boundary to write \\
Ouro & refused & no LoRA build and no per-token objectives (\cref{sec:limitations}) \\
\bottomrule
\end{tabular}
\end{table}

\subsection{The build an edit runs on}
\label{sec:build}

An edit needs the gradient of the residual stream through the layers above the
band, never a weight's. It runs on the architecture's LoRA build with the base
frozen and a rank-1 adapter that stays zero, through the same visitor
interface (\code{ModelFit}) every training objective uses, so no weight
gradient or optimiser state is held. The base is held in fp32, its edited
projections writable in place. When a base's fp32 weights and the edit's
working space do not fit the largest selected card, a Qwen3-family base is
held in bf16 with only the edited projections in fp32, the same tier policy
\Brain{} uses for frozen adapter bases. The edit's writes stay exact; only the
weights it never touches are held as a bf16 checkpoint stores them. Any other
architecture is refused before anything loads.

\subsection{The adapter and the report}
\label{sec:artifacts}

The factors of every solve of a projection are stacked (rows of $A$, columns
of $B$), so the adapter's rank is the number of associations times the passes
over the band, at scale one. It is written in \Brain{}'s adapter file layout
with a card naming the base and its family, and passes the same site check as
any fine-tuned adapter. The report (\code{edit.json}) holds the settings as
resolved (layers, leaf), every association's scores before, after and after
bf16 rounding, the summary rates, every solve's diagnostics (keys, $\lambda$,
the share the calibration reached for the median key, residual fraction,
preserved drift, the update's norm relative to the weight's,
and lower bounds on both systems' reciprocal condition numbers), whether the
moments were measured or reused, the target search's passes, and the
wall-clock time of each stage. The second moments are written beside it.

\paragraph{Batch and hold.} An edit runs every stage on one batch shape. What a
row of it holds varies by architecture far beyond the model's width: a Qwen3.5
build keeps each recurrent layer's state per token. Unless the rows are given,
the edit therefore measures them: two short probes run the edit path itself
(one association, one search step) at one and two rows, read the device's own
peak allocation, and take the most rows up to a cap whose fixed and per-row
bytes fit the card under the training reservation. The report records the batch
an edit ran with. The base is held in fp32 when it fits the card, else in bf16
with the edited projections in fp32; \code{--hold} asks for either.

\subsection{Surfaces}
\label{sec:surfaces}

\code{brain::ModelEditor::from\_pretrained(base)} takes the associations, the
preserved text or saved moments, the layers, the write share or a fixed
preservation weight, the group size, the search's step cap, margin and clamp,
the batch rows, the base's hold, the number of relation subjects and the device; \code{run}
returns the adapter, report and moments, \code{score} only scores. \code{brain
edit} exposes each setting as a flag (\code{--layers}, \code{--write-share},
\code{--group}, \code{--relation-subjects}, \code{--hold}, \dots) plus \code{--donor},
\code{--fold}, \code{--merge} and \code{--score}. The \code{edit} action of
the served training model takes the same settings, its inputs as artifact
digests or uploaded blobs (never paths), is cancellable, and can install the
edited model in the server's store. Every setting has a default; the plain
command edits with no configuration, writing its own preserved text when none
is given.

\subsection{Host linear algebra}
\label{sec:linalg}

The solves run on the host in fp64. \code{model::hostmath::linalg} provides a
left-looking Cholesky factorisation that computes the rows below each pivot in
parallel, refuses (rather than clamps) a matrix that is not positive definite,
and solves many right-hand sides as rows in parallel, plus a lower bound on
the reciprocal condition number that the report states. The products the
solve needs beyond the factorisations ($S=I+K^\top X$, the Gram matrix of the
keys in the primal form, the held keys' system the calibration factors at each
step, the Gram matrices of the diagnostics) are computed row by row in
parallel. Which form a solve takes, the keys' $n\times n$ system or the
projection's $i\times i$ one, follows from which is smaller.

\section{Evaluation}
\label{sec:evaluation}

\subsection{Protocol}
\label{sec:protocol}

Every experiment is a set of \fixed{three} runs on one NVIDIA
\fixed{A100-SXM4-80GB} (Deucalion, one edit at a time on the card), every run
with the binary built at \code{\SixSmallCommit}, a commit of \Brain{}'s trunk.
The numbers in this section are generated from each experiment's result record
(\cref{sec:records}), whose payload is the report \Brain{} wrote for each run.

\paragraph{Spread.} The target search starts from zero and is deterministic,
and the preserved text is a fixed file, so the second moments are identical
between runs. What differs between runs is what \Brain{} does not seed: the
relation subjects the base samples. Where the runs of a set differ, a share
(of facts, paraphrases or neighbours) is printed for every run in run order
(the neighbourhood facts of \cref{sec:eval-facts}: \SixSmallKept{}), and a
continuous quantity as its mean with the runs' range in parentheses; a single
value means every run agreed to the printed precision. Three runs give a range,
not an interval.

\paragraph{Metrics.} Scores are teacher forced on plain text, without a chat
template. An insertion \emph{holds} when every token of its target has
probability above \fixed{one half} (so the target is also the greedy
continuation), a stricter test than CounterFact's comparison of the new target
with the old; an erasure holds when its target's first token is below
\fixed{$0.05$}. \emph{Efficacy} is the share of associations that hold,
\emph{paraphrase} the share of held-out paraphrases that do. A neighbourhood
fact is \emph{kept} when its target's summed log-probability moved by at most
\NeighbourTolerance{} nats; we also report the mean absolute movement. A
neighbourhood probe shared by several associations is counted once. Whether
a neighbour still holds is no measure: real neighbours often sit near one
half, and a movement of a few hundredths flips them. \emph{Recovery resisted}
is the share of an erasure's recovery probes in which the target stays below
the floor (\cref{sec:erase}).

\paragraph{Data.} The six invented facts are the knowledge-edit sample's
(\code{samples/\allowbreak text/\allowbreak knowledge-edit/\allowbreak facts.jsonl}): a microcontroller's clock,
its watchdog timeout, its diagnostic port, a company's chief executive, a
fjord's country and a compiler's author, each with two training phrasings,
held-out paraphrases and one unrelated neighbourhood fact. Every edit's
preserved text is the first \fixed{2{,}000{,}000} bytes of WikiText-103's raw
training text~\cite{merity2017wikitext} (\code{wiki.train.raw} from
\code{wikitext-103-raw-v1.zip}; its sha256 is in each record). The relation
edits, the synthetic scale sets' generator and the donor's training records
are under \code{data/inputs/}.

\subsection{Writing new facts}
\label{sec:eval-facts}

On Qwen3-0.6B (layers \SixSmallLayers{}), every one of the \SixSmallAssocs{}
facts holds after the edit in every run: efficacy \SixSmallEfficacy{}, and
\SixSmallParaphrase{} of the held-out paraphrases. The unrelated neighbourhood
facts move by \SixSmallShift{} nats on average (largest \SixSmallMaxShift{}),
so a tolerance of \NeighbourTolerance{} nats keeps \SixSmallKept{} of them.
Rounding the edited projections to bf16, as a folded bf16 checkpoint stores
them, leaves efficacy at \SixSmallEfficacyBf{} and paraphrases at
\SixSmallParaphraseBf{}. On Qwen3-4B (layers \SixLargeLayers{}), efficacy is
\SixLargeEfficacy{} in every run, paraphrases
\SixLargeParaphrase{} (\SixLargeParaphraseBf{} at bf16), and \SixLargeKept{} of
the neighbourhood facts are kept (mean movement \SixLargeShift{}, largest
\SixLargeMaxShift{} nats). \Cref{tab:six} gives each fact: the probability of
its target's weakest token before and after, the search steps it took and the
representation gap (\cref{sec:spread}).

\begin{table}[t]
\centering\small
\caption{Six invented facts. ``Before'' and ``after'': the probability of the target's weakest
token on the prompt; ``search steps'': steps of the target search until the association converged;
``gap'': the share of its representation change still missing at the top of the band. A range is
the runs' range.}
\label{tab:six}
\begin{tabular}{llrrrr}
\toprule
Model & Association & before & after & search steps & gap \\
\midrule
Qwen3-0.6B (A100, 3 runs) & \code{ax42-clock} & 0.25 & 0.97 & 11 & 0.00 \\
 & \code{ax42-watchdog} & 0.06 & 0.91 & 17 & 0.01--0.02 \\
 & \code{ax42-uart} & 0.00 & 0.92 & 6 & 0.00 \\
 & \code{kelmar-ceo} & 0.00 & 0.72--0.76 & 13 & 0.00 \\
 & \code{fjord-lang} & 0.00 & 1.00 & 5 & 0.00 \\
 & \code{pyx-author} & 0.00 & 0.94 & 17 & 0.00 \\
Qwen3-4B (A100, 3 runs) & \code{ax42-clock} & 0.21 & 0.96--0.97 & 28 & 0.00 \\
 & \code{ax42-watchdog} & 0.07 & 0.99 & 8 & 0.00 \\
 & \code{ax42-uart} & 0.00 & 0.97 & 7 & 0.00 \\
 & \code{kelmar-ceo} & 0.00 & 0.98 & 20 & 0.00 \\
 & \code{fjord-lang} & 0.00 & 0.88 & 12 & 0.00 \\
 & \code{pyx-author} & 0.00 & 0.98--0.99 & 21 & 0.00 \\
\bottomrule
\end{tabular}

\end{table}

\paragraph{What the solves wrote.} On Qwen3-0.6B the first solve held
\SixSmallKeys{} keys (the edited ones, pinned context and relation subjects).
The weight calibrated beside them, $\lambda=\SixSmallLambda{}$, gives the
median edited key a share of \SixSmallShare{} of its change, and the solve's own
residual on the edited keys is \SixSmallResidual{} of the asked change, the
remainder of the calibrated share. The held keys' outputs moved by
\SixSmallDrift{} of the asked change (the preserved drift), and the projection
changed by \SixSmallRelNorm{} of its norm. After the band's passes the largest
representation gap of any fact is \SixSmallGapMax{}. On Qwen3-4B the same
quantities are \SixLargeShare{}, \SixLargeResidual{}, \SixLargeDrift{} and
\SixLargeGapMax{}.

\paragraph{Cost.} On Qwen3-0.6B the moments took \SixSmallMoments{}, the
target search \SixSmallSearch{} (\SixSmallPasses{} forward-and-backward passes,
at most \SixSmallStepsMax{} steps for any fact) and the solves
\SixSmallSolve{}; on Qwen3-4B \SixLargeMoments{}, \SixLargeSearch{}
(\SixLargePasses{} passes) and \SixLargeSolve{}. The solves run on the host in
fp64 (\cref{sec:implementation}), so on the A100 they, not the search, take
most of an edit's time, and their time is the host's.

\subsection{Interference within a relation}
\label{sec:eval-relation}

\begin{figure}[t]
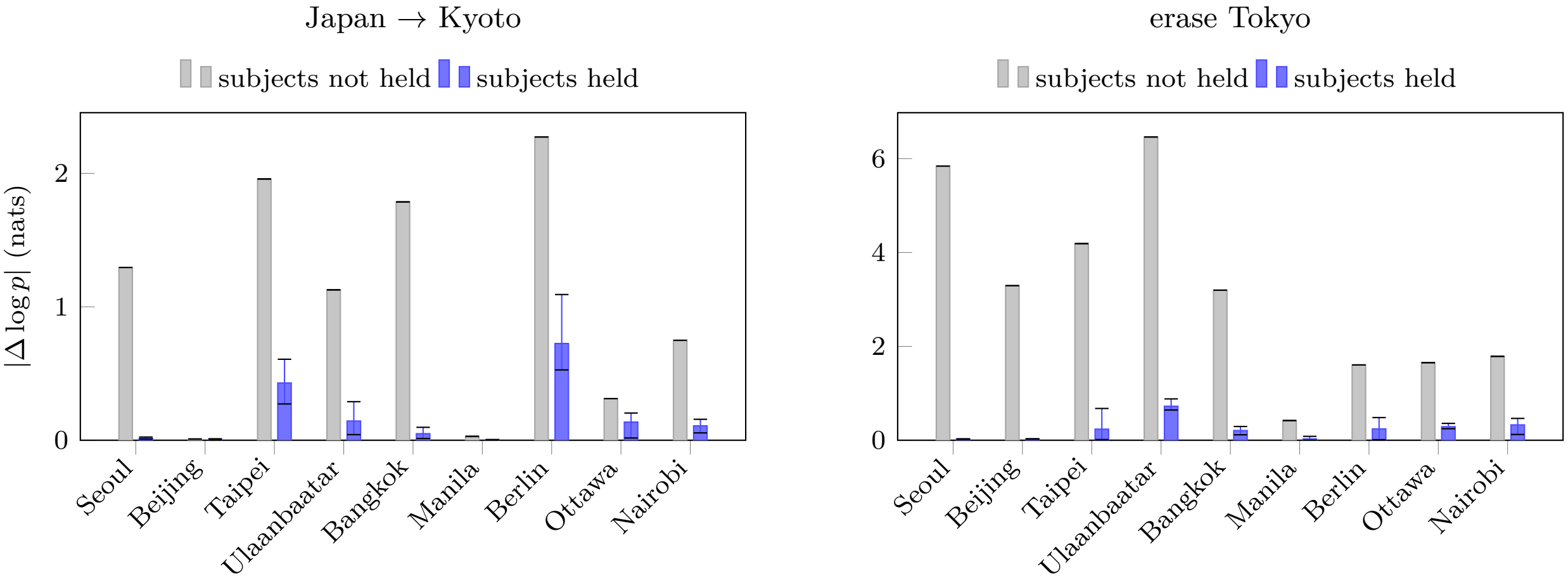

\centering
\begin{tikzpicture}
\begin{axis}[ybar, bar width=4pt, width=0.52\textwidth, height=5cm, ymin=0, enlarge y limits={upper, value=0.08}, xtick pos=bottom, ytick pos=left, ylabel={$|\Delta\log p|$ (nats)},
  symbolic x coords={Seoul,Beijing,Taipei,Ulaanbaatar,Bangkok,Manila,Berlin,Ottawa,Nairobi}, xtick=data,
  x tick label style={rotate=45, anchor=east, font=\footnotesize}, tick label style={font=\footnotesize},
  label style={font=\footnotesize}, title={Japan $\to$ Kyoto}, title style={font=\small, yshift=14pt},
  legend style={font=\footnotesize, at={(0.5,1.02)}, anchor=south, legend columns=2, draw=none}]
\input{plot-relation-kyoto}
\legend{subjects not held, subjects held}
\end{axis}
\end{tikzpicture}\hfill
\begin{tikzpicture}
\begin{axis}[ybar, bar width=4pt, width=0.52\textwidth, height=5cm, ymin=0, enlarge y limits={upper, value=0.08}, xtick pos=bottom, ytick pos=left,
  symbolic x coords={Seoul,Beijing,Taipei,Ulaanbaatar,Bangkok,Manila,Berlin,Ottawa,Nairobi}, xtick=data,
  x tick label style={rotate=45, anchor=east, font=\footnotesize}, tick label style={font=\footnotesize},
  title={erase Tokyo}, title style={font=\small, yshift=14pt},
  legend style={font=\footnotesize, at={(0.5,1.02)}, anchor=south, legend columns=2, draw=none}]
\input{plot-relation-erase}
\legend{subjects not held, subjects held}
\end{axis}
\end{tikzpicture}
\caption{How far each neighbouring capital's log-probability moved, with the relation's other subjects
held in place (blue) or not (grey): the mean over the three runs, the error bar the runs' range.}
\label{fig:relation-shift}
\end{figure}

Replacing Japan's capital with Kyoto, or erasing Tokyo as its capital, moves
the same relation for similar countries. We score nine capitals as the
neighbourhood (South Korea, China, Taiwan, Mongolia, Thailand, the
Philippines, Germany, Canada, Kenya) with relation subjects off and on
(\cref{tab:relation,fig:relation-shift}). Without them nothing is sampled and
the three runs are \RelKyotoUnkeptIdentical{}: the replacement moves the nine
by \RelKyotoUnkeptShift{} nats on average (up to \RelKyotoUnkeptUnnamedMax{})
and keeps \RelKyotoUnkeptKept{} of them; the erasure moves them by
\RelEraseUnkeptShift{} (up to \RelEraseUnkeptUnnamedMax{}) and keeps
\RelEraseUnkeptKept{}. With the subjects the base names held in place
(\RelKyotoKeptSubjects{} for each edit), the replacement's mean movement falls
to \RelKyotoKeptShift{} nats and the erasure's to \RelEraseKeptShift{}. The
base named \RelKyotoKeptNamedCount{} of the nine countries for the replacement
and \RelEraseKeptNamedCount{} for the erasure, in run order (\RelKyotoKeptNamedEvery{} in every run);
the named ones moved by at most \RelKyotoKeptNamedMax{} and
\RelEraseKeptNamedMax{} nats, the unnamed ones by up to
\RelKyotoKeptUnnamedMax{} and \RelEraseKeptUnnamedMax{}. So the subjects held
in place protect strongly, and the protection reaches part of the way to
subjects the base did not name: at the tolerance of \NeighbourTolerance{} nats
the replacement keeps \RelKyotoKeptKept{} and the erasure \RelEraseKeptKept{}
of the nine. Both edits hold in every run either way, and the erasure resists
every recovery probe. Holding the subjects made the first solve larger
(\RelKyotoKeptKeys{} keys instead of \RelKyotoUnkeptKeys{}); its solves took
\RelKyotoKeptSolve{} instead of \RelKyotoUnkeptSolve{}.

\begin{table}[t]
\centering\small
\caption{Replacement and erasure of Japan's capital on Qwen3-0.6B, with the relation's other subjects
held in place or not. ``Target first token'': its probability after the edit; neighbours: nine capitals. A range
is the runs' range; shares are given per run where the runs differ.}
\label{tab:relation}
\resizebox{\textwidth}{!}{\begin{tabular}{lcrrrr}
\toprule
Edit & relation kept & target first token & mean $|\Delta\log p|$ & neighbours kept & recovery resisted \\
\midrule
Japan $\to$ Kyoto (insert) & no & 1.00 & 1.06 & 22\% & -- \\
Japan $\to$ Kyoto (insert) & yes & 1.00 & 0.11--0.22 & 78/44/44\% & -- \\
erase Tokyo & no & 0.00 & 3.16 & 0\% & 100\% \\
erase Tokyo & yes & 0.00 & 0.18--0.29 & 56/44/33\% & 100\% \\
\bottomrule
\end{tabular}
}
\end{table}

\subsection{Transferring a fine-tune}
\label{sec:eval-donor}

\begin{figure}[t]
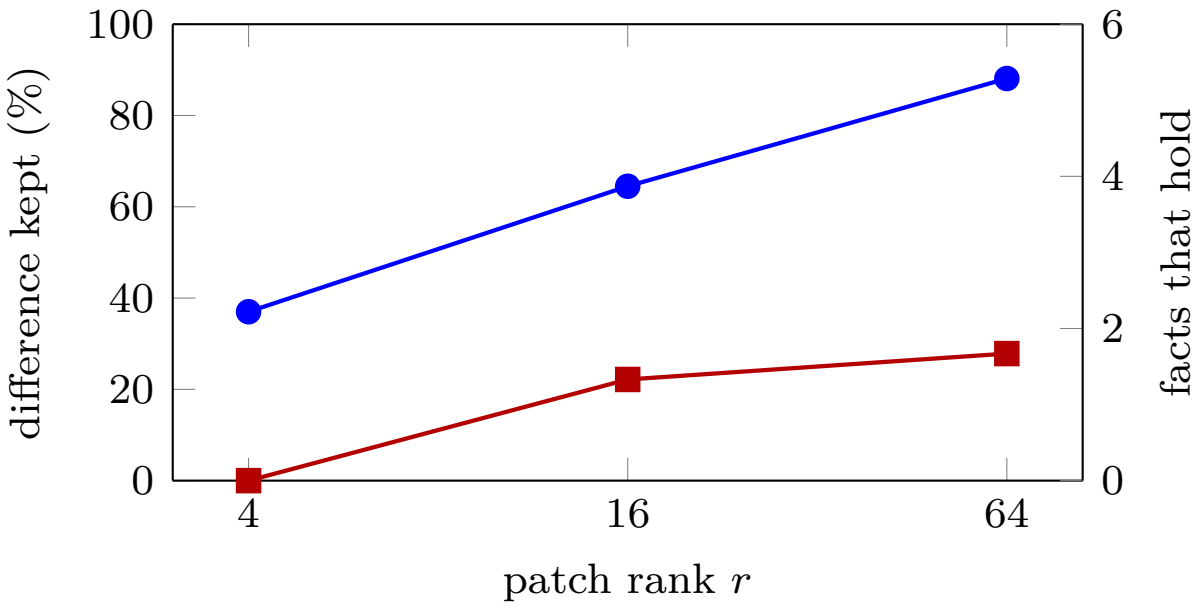

\centering
\begin{tikzpicture}
\begin{axis}[width=7.6cm, height=4.6cm, xmode=log, log basis x=2, xtick={4,16,64}, xticklabels={4,16,64},
  xlabel={patch rank $r$}, ylabel={difference kept (\%)}, ymin=0, ymax=100, axis y line*=left,
  tick label style={font=\footnotesize}, label style={font=\footnotesize}]
\input{plot-donor-energy}
\end{axis}
\begin{axis}[width=7.6cm, height=4.6cm, xmode=log, log basis x=2, xtick={4,16,64}, xticklabels={}, axis y line*=right, axis x line=none,
  ylabel={facts that hold}, ymin=0, ymax=6, tick label style={font=\footnotesize}, label style={font=\footnotesize}]
\input{plot-donor-holds}
\end{axis}
\end{tikzpicture}
\caption{Donor patch rank against the share of the fine-tune's difference it keeps (circles, left
axis) and the facts that hold on the patched base (squares, right axis), each the mean over the runs.}
\label{fig:donor-rank}
\end{figure}

In each of \DonorRuns{} runs, Qwen3-0.6B was fine-tuned in full on chat
records stating the six facts, each fine-tune drawing its own seed, and its
difference from the base was compressed at ranks 4, 16 and 64, folded into the
base and scored on the facts' plain prompts with \code{--score}
(\cref{tab:donor,fig:donor-rank}). All \DonorSitesSixtyFour{} linears changed.
The donors learned \DonorHoldsDonor{} of the \DonorFacts{} facts in this form
(one value per run); the base held \DonorHoldsBase{}. The rank-64 patch, which
keeps \DonorEnergySixtyFour{} of the difference, makes the base hold
\DonorHoldsSixtyFour{}, the same set as its donor \DonorSameSet{}; its weakest
target tokens are within \DonorMaxGap{} of the donor's (largest gap per run).
At rank 16 (\DonorEnergySixteen{} kept) \DonorHoldsSixteen{} hold, at rank 4
(\DonorEnergyFour{}) \DonorHoldsFour{}: a full fine-tune's difference is
spread over many directions, and the eighth or so of its energy that a rank-64
patch drops carries part of what it learned.

\begin{table}[t]
\centering\small
\caption{Donor transfer on Qwen3-0.6B: the probability of each fact's weakest target token on the
base, the fully fine-tuned donor and the base with the donor's difference compressed to rank $r$
folded in. ``Difference kept'': $\lVert BA\rVert_F^2/\lVert D\rVert_F^2$ pooled over all linears.
Shares and counts are given per run where the runs differ; a probability range is the runs' range.}
\label{tab:donor}
\resizebox{\textwidth}{!}{\begin{tabular}{lrrrrrrrr}
\toprule
Model & difference kept & holds & \code{ax42-clock} & \code{ax42-watchdog} & \code{ax42-uart} & \code{kelmar-ceo} & \code{fjord-lang} & \code{pyx-author} \\
\midrule
base & -- & 0/6 & 0.25 & 0.06 & 0.00 & 0.00 & 0.00 & 0.00 \\
donor (full fine-tune) & -- & 3/2/4 of 6 & 0.95--0.98 & 0.64--0.92 & 0.21--0.76 & 0.00 & 0.27--0.66 & 0.00--0.02 \\
base + rank 4 & 37/38/36\% & 0/6 & 0.39--0.46 & 0.09--0.13 & 0.00 & 0.00 & 0.01--0.03 & 0.00 \\
base + rank 16 & 64/66/63\% & 1/1/2 of 6 & 0.66--0.79 & 0.16--0.51 & 0.01--0.13 & 0.00 & 0.01--0.30 & 0.00--0.01 \\
base + rank 64 & 88/89/88\% & 2/1/2 of 6 & 0.92--0.94 & 0.37--0.80 & 0.11--0.44 & 0.00 & 0.09--0.39 & 0.00--0.01 \\
\bottomrule
\end{tabular}
}
\end{table}

\subsection{Scale}
\label{sec:eval-scale}

Ten and a hundred synthetic associations (a generated subject, one of a few
relation templates, a generated target; \code{data/inputs/scale\_gen.py}) are
edited together on Qwen3-0.6B, reusing the second moments of the six-fact runs
(\cref{tab:scale-arch}). Ten hold \ScaleTenEfficacy{} (not holding:
\ScaleTenFailed{}), with \ScaleTenParaphrase{} of the paraphrases and
\ScaleTenKept{} of the distinct neighbourhood probes kept.

A hundred, with relation subjects as everywhere else, hold only
\ScaleHundredEfficacy{}. The target search is not the cause: it converged for
\ScaleHundredConverged{} of the hundred associations in every run, but the
solves wrote almost none of what it found (largest representation gap
\ScaleHundredGapMax{}). The first solve held \ScaleHundredKeys{} keys, most of
them the relation subjects' (each association's phrasings with
\ScaleHundredSubjectsMean{} other subjects of its relation on average), against a projection \fixed{3{,}072} wide:
they occupy every direction of its input, and calibrated beside them the median
edited key's share reaches only \ScaleHundredShare{} at the smallest weight
tried, leaving a residual of \ScaleHundredResidual{}. The same hundred
associations without relation subjects hold \ScaleHundredUnkeptEfficacy{},
with \ScaleHundredUnkeptParaphrase{} of the paraphrases, but keep
\ScaleHundredUnkeptKept{} of the neighbourhood probes: the first solve then
held \ScaleHundredUnkeptKeys{} keys, the median key's share is
\ScaleHundredUnkeptShare{}, and the residual \ScaleHundredUnkeptResidual{}.
Holding the relations' other subjects in place and writing a hundred changes
into those relations in one solve do not fit in one projection of this width;
the edit's report states the share it reached. The searches took
\ScaleTenSearch{}, \ScaleHundredSearch{} and \ScaleHundredUnkeptSearch{}, the
solves \ScaleTenSolve{}, \ScaleHundredSolve{} and \ScaleHundredUnkeptSolve{}.

\subsection{Search rescaling and calibration beside held keys}
\label{sec:eval-variant}

Two of the method's choices matter only when many associations are edited
together: each association's search gradient is rescaled to its own mean
(\cref{sec:search}), and $\lambda$ is calibrated beside the held keys
(\cref{sec:solve}). The edits of \cref{sec:eval-facts,sec:eval-relation} and
the ten and the hundred associations with relation subjects were also run,
three times each, with \Brain{} at \code{\VariantCommit}, which has neither.
Its search takes the batch loss as a mean over every association's tokens and
does not divide the decay on each association's vector the same way, so the
decay weighs $N$ times its setting for $N$ associations searched together. It
calibrates $\lambda$ on the edited keys alone, although the held keys take
room beside them. With six facts neither is apparent. At a hundred
associations efficacy is \VariantEfficacy{} in all three runs: every
association's search runs all \VariantSteps{} steps and ends at a mean target
loss of \VariantLoss{} nats. The first solve's residual on the
edited keys grows with the keys held, \VariantResidualByKeys{} (residual at
number of keys, three-run means, from the smallest relation edit to a hundred
associations), against the \fixed{0.1} the calibration asks for. This variant
solves in the keys' $n\times n$ form whatever their number, and its
hundred-association solves took
\VariantSolve{}. The two choices are changed together here, not one at a time.

\subsection{Other architectures}
\label{sec:eval-arch}

The six facts are also edited, with the same preserved text, in a Llama and a
Qwen2 checkpoint served by the Qwen3 trainer, in the released Qwen3.5-0.8B (a
hybrid of Gated-DeltaNet and attention layers, the first family other than the
Qwen3 trainer's), and in an 8-billion-parameter Llama, the last both with its
base held in fp32 and with its untouched weights held in bf16 and its edited
projections in fp32 (\code{--hold bf16}), which is what lets it be edited on a
card its fp32 weights do not fit (\cref{tab:scale-arch}).

The Llama 1.3B checkpoint holds \ArchLlamaSmallEfficacy{} of the facts, with
\ArchLlamaSmallParaphrase{} of the paraphrases and \ArchLlamaSmallKept{} of the
neighbours kept. The Qwen2 checkpoint, a reasoning-distilled model, holds
\ArchQwenTwoEfficacy{}, with \ArchQwenTwoParaphrase{} of the paraphrases and
\ArchQwenTwoKept{} of the neighbours kept (mean movement \ArchQwenTwoShift{}
nats). Qwen3.5-0.8B holds \ArchQwenFiveSmallEfficacy{}, with \ArchQwenFiveSmallParaphrase{} of the
paraphrases and \ArchQwenFiveSmallKept{} of the neighbours kept; its trainable
build keeps each recurrent layer's state per token, so a row of its batch holds
far more than its width suggests, and the batch is measured on the card before
the edit (\cref{sec:implementation}). The 8B Llama held in fp32 holds
\ArchLlamaEightFpEfficacy{}, with \ArchLlamaEightFpParaphrase{} of the
paraphrases and \ArchLlamaEightFpKept{} of the neighbours kept (largest
movement \ArchLlamaEightFpMaxShift{} nats); held in bf16 it holds
\ArchLlamaEightEfficacy{}, with \ArchLlamaEightParaphrase{} and
\ArchLlamaEightKept{} (largest movement \ArchLlamaEightMaxShift{}), and
\ArchLlamaEightEfficacyBf{} after its edited projections are rounded to bf16.
Its search took \ArchLlamaEightFpSearch{} held in fp32 and
\ArchLlamaEightSearch{} in bf16, its solves \ArchLlamaEightFpSolve{} and
\ArchLlamaEightSolve{}.

\begin{table}[t]
\centering\small
\caption{Scale and architecture runs: the card and the number of runs each row comes from. Shares
are given per run where the runs differ; times are the runs' range.}
\label{tab:scale-arch}
\resizebox{\textwidth}{!}{\begin{tabular}{lcrrrrr}
\toprule
Model, associations & card, runs & efficacy & paraphrase & neighbours kept & search & solve \\
\midrule
Qwen3-0.6B, 10 synthetic & A100, 3 & 90\% & 50/50/40\% & 50/100/38\% & 18\,s & 125--131\,s \\
Qwen3-0.6B, 100 synthetic & A100, 3 & 5\% & 0/1/0\% & 88/62/62\% & 118--119\,s & 726--757\,s \\
Qwen3-0.6B, 100 synthetic, no relation subjects & A100, 3 & 100\% & 44\% & 0\% & 118--119\,s & 177--179\,s \\
deepseek-coder-1.3b (Llama) & A100, 3 & 100\% & 86\% & 100/100/83\% & 7\,s & 561--598\,s \\
R1-Distill-Qwen-1.5B (Qwen2) & A100, 3 & 100\% & 14\% & 83/67/67\% & 12\,s & 851--946\,s \\
Qwen3.5-0.8B (Qwen3.5) & A100, 3 & 100\% & 86\% & 67/83/83\% & 21\,s & 253--286\,s \\
R1-Distill-Llama-8B (Llama, bf16-held base) & A100, 3 & 100\% & 86\% & 100\% & 15\,s & 1684--1791\,s \\
R1-Distill-Llama-8B (Llama, fp32-held base) & A100, 3 & 100\% & 86\% & 100\% & 21\,s & 1525--1774\,s \\
\bottomrule
\end{tabular}
}
\end{table}

\section{Limitations}
\label{sec:limitations}

\begin{itemize}
\item \textbf{Small sets, three runs, no benchmark.} Every result is three
  runs on one card of a handful of associations, or of ten or a hundred
  synthetic ones (\cref{tab:records}). The rates are shares of six facts or nine
  neighbours, given per run, with no interval; they show the method works as
  described, not how often it does on CounterFact or zsRE, and no other editing
  method is run beside it. The runs differ only through what \Brain{} does not
  seed (the relation subjects the base names), and they differ most in how many
  neighbours are kept.
\item \textbf{Weak specificity probes for the invented facts.} Each invented
  fact's neighbourhood fact is unrelated to it, so keeping it says little about
  specificity; the relation edits (\cref{sec:eval-relation}), whose neighbours
  share the edited relation, are the specificity measurement.
\item \textbf{No ablations.} The calibrated weight, the per-token stopping
  margin, pinned context, relation subjects and the second pass are each
  described with the reason for it, but none is measured against the method
  without it, and the search's settings (\cref{sec:search}) are not swept.
  \Cref{sec:eval-variant} changes two choices together, not separately.
\item \textbf{Measured edit types.} Insertion, replacement, erasure and donor
  patches are measured here. Sequential groups, an explicit \code{keep} list and
  editing a model again after folding an edit in are exercised by \Brain{}'s tests
  on small models, not measured on released checkpoints.
\item \textbf{Generalisation varies by model.} Held-out paraphrases hold for
  most of them on some checkpoints and for few on others
  (\cref{sec:eval-arch}); why is not established.
\item \textbf{Associations, not abilities.} An edit writes what a prompt about
  a subject continues with. Whether a model that now knows a clock frequency
  also reasons with it is not measured; paraphrases reach only some way, and
  facts and abilities that are not associations are what training is for.
\item \textbf{Unnamed neighbours move.} Keeping the relation's subjects
  protects those the base names, and only in the least-squares sense; subjects
  the base did not name can still move (\cref{sec:eval-relation}). A caller who
  needs them kept lists them in \code{keep}.
\item \textbf{Many edits in one solve.} Held rows grow with every association
  (its pinned context and its relation's subjects in every phrasing); at a
  hundred associations on Qwen3-0.6B they fill the edited projection's input,
  and the edit then either holds the relations in place or writes the changes,
  not both (\cref{sec:eval-scale}). Editing in sequential groups, holding fewer
  subjects per association, or weighting held rows below edited ones are the
  obvious remedies; none is measured here.
\item \textbf{Cost.} The solves run on the host in fp64 and take most of an
  edit's time on the A100; the calibration beside held keys adds a
  factorisation per step of its search. Both are measured here up to a hundred
  associations on one model.
\item \textbf{Donor transfer.} Measured on three fine-tunes of one recipe
  and one dataset, whose donors learned only some of what they were trained
  on. A patch transfers what the donor learned; it does not judge whether that
  was worth learning, and it is not compared with a LoRA fine-tune of the same
  rank.
\item \textbf{Architectures.} Ouro has no LoRA build, which every edit runs on,
  and no per-token objectives, which scoring, the target search and the
  erasure's weighted unlikelihood read; editing it needs both, plus seams that
  tell the visits of its shared layers apart. Inkling2 has routed experts only
  and revisits layers through retained states, so there is no single projection
  and residual boundary to write. Both are refused by name. The Qwen3.5 seams
  are measured on one released checkpoint; the Qwen3.5-MoE and Ripple seams are
  verified on small randomly initialised models (capture, gradient check, an
  edit that holds), not on released checkpoints.
\item \textbf{bf16-held bases.} Holding a base's untouched weights in bf16
  lets an 8-billion-parameter model be edited on a card its fp32 weights do
  not fit; this is measured on one such model, compared with the same base held
  in fp32 on a card both fit (\cref{sec:eval-arch}).
\item \textbf{Preserved text the base writes.} Without a preserved-text file
  the base writes a few thousand tokens, fewer than a wide projection's input
  is wide; the moment is then singular, the ridge rather than the text sets the
  preservation weight, and edits of different models are no longer preserved
  alike. Every edit measured here is given the same preserved text; the
  base-written default is not measured.
\end{itemize}

\appendix
\section{Result records}
\label{sec:records}

Every number in \cref{sec:evaluation} is generated from the record listed for
its experiment in \cref{tab:records}, under the report's \code{data/}
directory. A record names the \Brain{} commit whose binary produced it, the exact
commands, the card and Slurm job, the model's revision, the sha256 of every raw
output, and what it does not establish; its payload is the report \Brain{} wrote
for each run. The directory also holds pilot runs on an NVIDIA Tesla P40 and an
earlier donor-transfer run set, marked \emph{superseded}, from which no number
here is drawn, and the run sets of \cref{sec:eval-variant}, marked
\emph{invalidated} because they do not measure the method as described.

\begin{table}[h]
\centering\small
\caption{The record each experiment's numbers come from: the card, the number of runs and the
record's status.}
\label{tab:records}
\begin{tabular}{lrrl}
\toprule
Record & card & runs & status \\
\midrule
\code{six-facts-qwen3-0.6b-a100-fixed} & A100 & 3 & verified \\
\code{six-facts-qwen3-4b-a100-fixed} & A100 & 3 & verified \\
\code{relation-kyoto-unkept-qwen3-0.6b-a100-fixed} & A100 & 3 & verified \\
\code{relation-kyoto-kept-qwen3-0.6b-a100-fixed} & A100 & 3 & verified \\
\code{relation-erase-unkept-qwen3-0.6b-a100-fixed} & A100 & 3 & verified \\
\code{relation-erase-kept-qwen3-0.6b-a100-fixed} & A100 & 3 & verified \\
\code{donor-transfer-qwen3-0.6b-a100-fixed} & A100 & 3 & verified \\
\code{scale-10-qwen3-0.6b-a100-fixed} & A100 & 3 & verified \\
\code{scale-100-qwen3-0.6b-a100-fixed} & A100 & 3 & verified \\
\code{scale-100-unkept-qwen3-0.6b-a100-fixed} & A100 & 3 & verified \\
\code{arch-llama-1.3b-a100-fixed} & A100 & 3 & verified \\
\code{arch-qwen2-1.5b-a100-fixed} & A100 & 3 & verified \\
\code{arch-qwen35-0.8b-a100-fixed} & A100 & 3 & verified \\
\code{arch-llama-8b-bf16-a100-fixed} & A100 & 3 & verified \\
\code{arch-llama-8b-a100-fixed} & A100 & 3 & verified \\
\bottomrule
\end{tabular}

\end{table}

\bibliographystyle{unsrtnat}
\bibliography{references}
\end{document}